\documentclass[preprint,3p,11pt]{elsarticle}
\usepackage{amsmath,booktabs,graphicx,array,tabularx}
\usepackage[hidelinks]{hyperref}\usepackage[section]{placeins}
\usepackage{etoolbox}\AtBeginEnvironment{table}{\linespread{1}\selectfont}
\newcommand{\xin}{x_{\mathrm{in}}}\newcommand{\xout}{x_{\mathrm{out}}}\newcommand{\hfg}{h_{\mathrm{fg}}}\newcommand{\dhin}{\Delta h_{\mathrm{in}}}\newcommand{\qlut}{q_{\mathrm{LUT}}}
\newcolumntype{P}[1]{>{\raggedright\arraybackslash}p{#1}}\newcolumntype{Y}{>{\raggedright\arraybackslash}X}
\journal{Applied Thermal Engineering}
\begin{document}
\begin{frontmatter}

\title{General-purpose tabular foundation models outperform domain-specific models for critical heat flux prediction across fluids and geometries}
\author[cu]{Doyeong Lim\corref{cor1}}
\ead{dylim26@chosun.ac.kr}
\cortext[cor1]{Corresponding author.}
\affiliation[cu]{organization={Department of Nuclear Engineering, Chosun University},addressline={10 Chosundae 1-gil, Dong-gu},city={Jeonnam-Gwangju},postcode={61452},country={Republic of Korea}}

\begin{abstract}
In this study, general-purpose tabular foundation models were evaluated for critical heat flux (CHF) prediction and compared with CHF-PT, a foundation model trained on CHF data. The weights of the general-purpose models stay frozen, and the CHF data are supplied as context. Nine such models, CHF-PT and 14 tuned conventional and deep-learning models were tested on the CHF-PT database (32,271 points, seven fluids, 15 geometries). All nine general-purpose models had a lower mean absolute percentage error (MAPE) than CHF-PT over the 3,219 test points. The model selected on validation data, Nori 1.5, reduced the MAPE from 7.5\% to 4.0\% over all test points and from 19.6\% to 9.0\% averaged over 19 fluid--geometry domains, whereas the best tuned model, a Gaussian process, reached 5.6\% and 10.4\%, respectively. When complete water-tube data sets were withheld, Nori achieved a MAPE of 12.9\%, compared with a published 15.4\% for CHF-PT and 23--32\% for six tuned models. Its 90\% prediction intervals covered 89.6\% of the test points without calibration, with a median relative width of 5.4\%, compared with 15.6\% for CHF-PT. Additionally, 282 rows with displaced columns were found in the public database, and the advantage over CHF-PT remained without them. However, no model was reliable for an unseen geometry without target data, and the effect of heated length was underestimated. These results indicate that supplying CHF data to a general-purpose foundation model is more effective than training a specific one, and new measurements can be added without retraining.
\end{abstract}

\end{frontmatter}

\section*{Nomenclature}
{\small\noindent\begin{tabular}{@{}ll@{\quad}ll@{}}
$D$ & tube inner diameter, m & $\xin,\ \xout$ & inlet and exit thermodynamic quality \\
$G$ & mass flux, kg\,m$^{-2}$\,s$^{-1}$ & $z_0$ & cut position, m \\
$\hfg$ & latent heat, kJ\,kg$^{-1}$ & ANN & artificial neural network \\
$\dhin$ & inlet subcooling, kJ\,kg$^{-1}$ & CHF & critical heat flux \\
$k$ & points supplied from the target & DNN & deep neural network \\
$L$ & heated length, m & LUT & look-up table \\
$P$ & pressure, kPa & MAPE & mean absolute percentage error \\
$q$ & heat flux, kW\,m$^{-2}$ & MLP & multilayer perceptron \\
$\qlut$ & CHF from the LUT, kW\,m$^{-2}$ & rRMSE & relative root-mean-square error \\
\end{tabular}}

\section{Introduction}
Critical heat flux (CHF) is the limit point of boiling heat transfer, and it restricts the power of water-cooled reactors, steam generators, electronics coolers, fusion heat sinks and other boiling equipment. When the heat flux exceeds the CHF, the liquid no longer wets the heated surface sufficiently, and a sudden increase in the wall temperature can occur \cite{katto94}. The transition is caused by the departure from nucleate boiling in subcooled and low-quality flow, and by the dryout of the liquid film at high quality. In the case of pool boiling, models have been proposed based on the hydrodynamic instability \cite{zuber}, the contact angle and orientation \cite{kandlikar} and the interaction of bubbles \cite{zhang23}. However, no single mechanism covers all conditions.

Owing to this complexity, the design of boiling equipment relies on empirical correlations \cite{tong,bowring,katto84,shah87,hall1,hall2}, mechanistic models \cite{weisman,celata} and, for water in tubes, the look-up table (LUT) \cite{lut95,lut}. On the other hand, other fluids and geometries need their own correlations, such as those for helical coils \cite{hardik}, pool boiling on structured or inclined surfaces \cite{liang1,liang2}, sprays \cite{estes}, one-sided heating \cite{boscary98} and swirl tubes \cite{inasaka}. This means that a designer who changes the geometry usually has to change the prediction tool as well.

To overcome the complexity, machine learning for CHF has been studied over the past three decades, with neural networks \cite{moon,vaziri}, neuro-fuzzy systems \cite{zafer}, support vector machines \cite{jiang13,helee} and Gaussian processes \cite{jiang20}. Two reviews cover the wider field of boiling \cite{suh,chu}. The release of the U.S. Nuclear Regulatory Commission (NRC) database and the OECD/NEA benchmark based on it \cite{wu23} gave a common basis to this field.

Table~\ref{tab:lit} summarizes the studies closest to this work. Most of them used the NRC database, which is also the basis of the LUT \cite{nrc}. With the exit quality as an input, Transformers \cite{zhou24}, variational autoencoders \cite{alsafadi}, physics-informed networks \cite{ahmed} and residual networks \cite{cazzola} reported a mean absolute percentage error (MAPE) of 6.6--10.1\%. The choice of inputs \cite{wang25} and self-attention networks \cite{yang26} were also studied. With the inlet conditions as inputs, networks that correct the Biasi or Bowring correlation reported errors of 2--3\% \cite{furlong25,furlong26a}. The two groups cannot be compared directly, because the heat balance damps the error when the inlet conditions are given. Other hybrid models of physics and machine learning were studied in Refs.~\cite{wu25,khalid,zhao20,mahmud}.

Other geometries were mostly studied one at a time, such as narrow rectangular channels \cite{kimh}, downward-facing surfaces \cite{zhangj}, rod bundles \cite{zhao21,marc,shoaib,furlong26b} and flow boiling in microgravity \cite{mudawar24}, and transfer learning was proposed for scarce data \cite{furlongtl}. Uncertainty was estimated by Bayesian networks \cite{mondal25,mondal26}, deep ensembles \cite{abulawi,furlong25} or generative models \cite{alsafadi}.

These models were trained and tuned for one data set, and new data require retraining. Furthermore, the accuracy decreases when complete experimental campaigns are held out. Saraswat \cite{saraswat} reported that the error of a direct learner increased from 4.7\% to 11.9\%. In a leave-one-source-out study, Yoladi \cite{yoladi} reported pooled root-mean-square percentage errors of 23.2\% for boosted trees and 21.2\% for the LUT, which decreased to 11.8\% and 6.1\% without four dominant sources. The coverage of 90\% prediction intervals decreased to 71\% under cross-source validation \cite{naffakh}.

Recently, a different paradigm has emerged: foundation models, which are pre-trained on broad data and then applied to many tasks \cite{bommasani}. In large language models, in-context learning showed that such a model can learn a task from examples placed in its input, without changing its weights \cite{brown}. This is important for CHF because CHF databases are small by deep-learning standards, and on data sets of this size boosted trees have often matched or outperformed deep networks \cite{grin,shwartz}. Zhou et al.\ \cite{chfpt} proposed CHF-PT, a foundation model specific to CHF. It is a Transformer trained on a consolidated database of 32,271 points covering seven fluids and 15 geometries, and its target is the residual to the Zuber correlation. CHF-PT outperformed the baselines tested in that study and could be fine-tuned to a new geometry with few points.

\begin{table}[tp]\centering\footnotesize
\caption{Machine-learning studies of CHF closest to this work. Errors are those of the best model as published. The data, the metrics and the evaluated points differ, so the rows are not a ranking, except for the last two. s.d.: standard deviation.}\label{tab:lit}
\setlength{\tabcolsep}{4pt}
\begin{tabularx}{\textwidth}{@{}P{3.2cm}YP{2.3cm}P{2.6cm}P{3.1cm}@{}}\toprule
Study & Best model & Points & Test split & Error \\ \midrule
\multicolumn{5}{@{}l}{\emph{Water in tubes, inlet conditions as inputs}}\\
Furlong 2025 \cite{furlong25} & DNN ensemble correcting Biasi & dryout subset & random 10\% & MAPE 1.85\% \\
Furlong 2026a \cite{furlong26a} & DNN correcting Bowring & 24,579 & random 10\% & MAPE 2.90\%, rRMSE 4.28\% \\
Saraswat 2026 \cite{saraswat} & Boosted trees correcting a Bowring-type correlation & 24,579 & campaigns & MAPE 3.94\% \\ \midrule
\multicolumn{5}{@{}l}{\emph{Water in tubes, exit quality as an input}}\\
Zhao 2020 \cite{zhao20} & Random forest correcting LUT & 1,439 tube points (1,865 in total) & 10-fold cross-validation & rRMSE 5\% (tubes) \\
Khalid 2023 \cite{khalid} & Neural network correcting LUT & 5,877 & random 20\% & rRMSE 9.3\% \\
Grosfilley 2025 \cite{gros} & Neural network & about 25,000 & random 20\% & s.d.\ of predicted/measured 12.3\% \\
Zhou 2024 \cite{zhou24} & Transformer & 24,579 & 64/16/20\%, five-fold cross-validation & MAPE 7.22\% (all points) \\
Alsafadi 2025 \cite{alsafadi} & Variational autoencoder & about 25,000 & 10\% & MAPE 7.26\% \\
Ahmed 2025 \cite{ahmed} & Physics-informed network & 24,579 & 20\% & MAPE 10.1\% \\
Cazzola 2026 \cite{cazzola} & Residual network & 22,872 & random 10\%, by source & MAPE 6.6\% \\
Furlong 2026c \cite{furlong26c} & DNN correcting LUT & 24,320 & random 5\% & MAPE 8.29\% \\ \midrule
\multicolumn{5}{@{}l}{\emph{Seven fluids, 15 geometries}}\\
Zhou 2027 \cite{chfpt} & CHF-PT, Transformer pre-trained on CHF data & 32,271 & random 10\% & MAPE 7.5\%; 19.6\% averaged over domains \\
\textbf{This work} & \textbf{General-purpose foundation model, frozen, CHF data as context} & \textbf{32,271} & \textbf{same partitions} & \textbf{MAPE 4.0\%; 9.0\% averaged over domains} \\ \bottomrule
\end{tabularx}\end{table}

\begin{figure}[t]\centering\includegraphics[width=\textwidth]{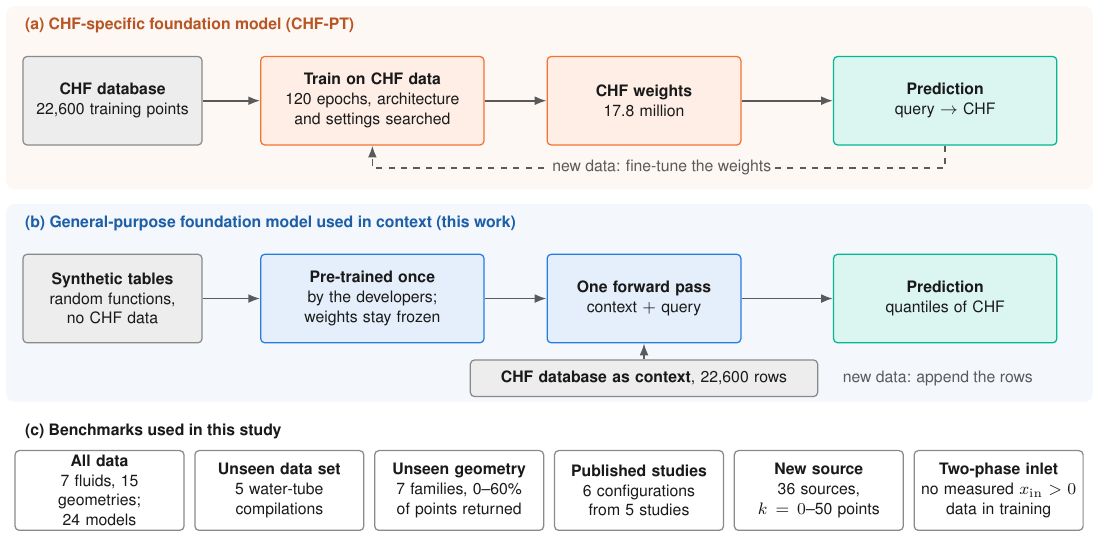}
\caption{Two routes to a CHF foundation model, and the benchmarks used to compare them.}\label{fig:routes}\end{figure}

General-purpose tabular foundation models take a different route, as shown in Fig.~\ref{fig:routes}. They are pre-trained once on very large collections of tables, in most cases synthetic, and then predict from examples supplied at inference time without a weight update \cite{muller,hollmann23,tabpfn,tabicl}. It was reported that their relative advantage can decrease when data are split by group \cite{beyond}. In thermal engineering, one of them was applied to the performance maps of heat pumps and compressors \cite{vadadkar}. However, we found no published application to CHF.

The CHF databases contain about $10^4$ points, whereas foundation models obtain their strength from pre-training on a very broad range of problems. Therefore, we postulated that it is more effective to supply the CHF data as context to a model that already knows how tables behave than to pre-train a model on the limited CHF data.

In this study, to confirm this hypothesis, both routes were compared on the database, partitions and metrics of CHF-PT. The contributions are as follows:
\begin{itemize}
\item to our knowledge, the first evaluation of general-purpose tabular foundation models for CHF, in which nine models with frozen weights were compared with CHF-PT and 14 tuned conventional and deep-learning models over seven fluids and 15 geometries;
\item five further benchmarks for different uses: an unseen data set, an unseen geometry, published water-tube configurations, a new source with few points, and two-phase inlets;
\item an analysis of the prediction intervals, the parametric trends and the accuracy over the operating range, which are important for design; and
\item a check of the public multi-fluid database against its sources, by which 282 rows with displaced columns, including the CHF value, were found.
\end{itemize}

\section{Data}
\subsection{Multi-fluid database}
The main benchmark uses the released CHF-PT database and its partitions \cite{chfpt} (Table~\ref{tab:fluids}): 22,600 training, 3,227 validation, 3,225 calibration and 3,219 test points. The partition is random within each fluid--geometry domain, and near-duplicate operating points were kept in one subset by the authors of the database. Water in round tubes accounts for 94\% of the points, and the other 18 domains are small.

\begin{table}[t]\centering\small
\caption{Multi-fluid database \cite{chfpt} by geometry.}\label{tab:fluids}
\resizebox{\textwidth}{!}{\begin{tabular}{@{}llrrrcc@{}}\toprule
Geometry & Fluids & Total & Train & Test & $P$ (MPa) & CHF (MW\,m$^{-2}$) \\ \midrule
Round tube & water & 30,411 & 21,297 & 3,039 & 0.1--20.7 & 0.018--28.8 \\
Rod bundle & water & 776 & 543 & 77 & 2--16.9 & 0.012--4.36 \\
Annulus & water & 377 & 264 & 37 & 4.13--15.5 & 0.8--6 \\
Helical coil & R123, R134a & 286 & 200 & 28 & 0.109--0.68 & 0.0377--0.42 \\
Pin-fin surface & water, FC-72 & 166 & 116 & 15 & 0.101 & 0.155--2.19 \\
Spray on flat surface & water, FC-72, FC-77, PF-5052 & 95 & 67 & 8 & 0.091--0.101 & 0.68--6.38 \\
Fusion components (six types) & water & 88 & 63 & 8 & 0.5--1.5 & 6.8--41.9 \\
Plate & water & 48 & 33 & 5 & 0.1--1.01 & 2.1--14.7 \\
Rectangular channel & nPFH & 24 & 17 & 2 & 0.124--0.183 & 0.123--0.391 \\
\midrule All & 7 fluids & 32,271 & 22,600 & 3,219 & 0.091--20.7 & 0.012--41.9 \\
\bottomrule\end{tabular}}\end{table}

\begin{figure}[tp]\centering\includegraphics[width=\textwidth]{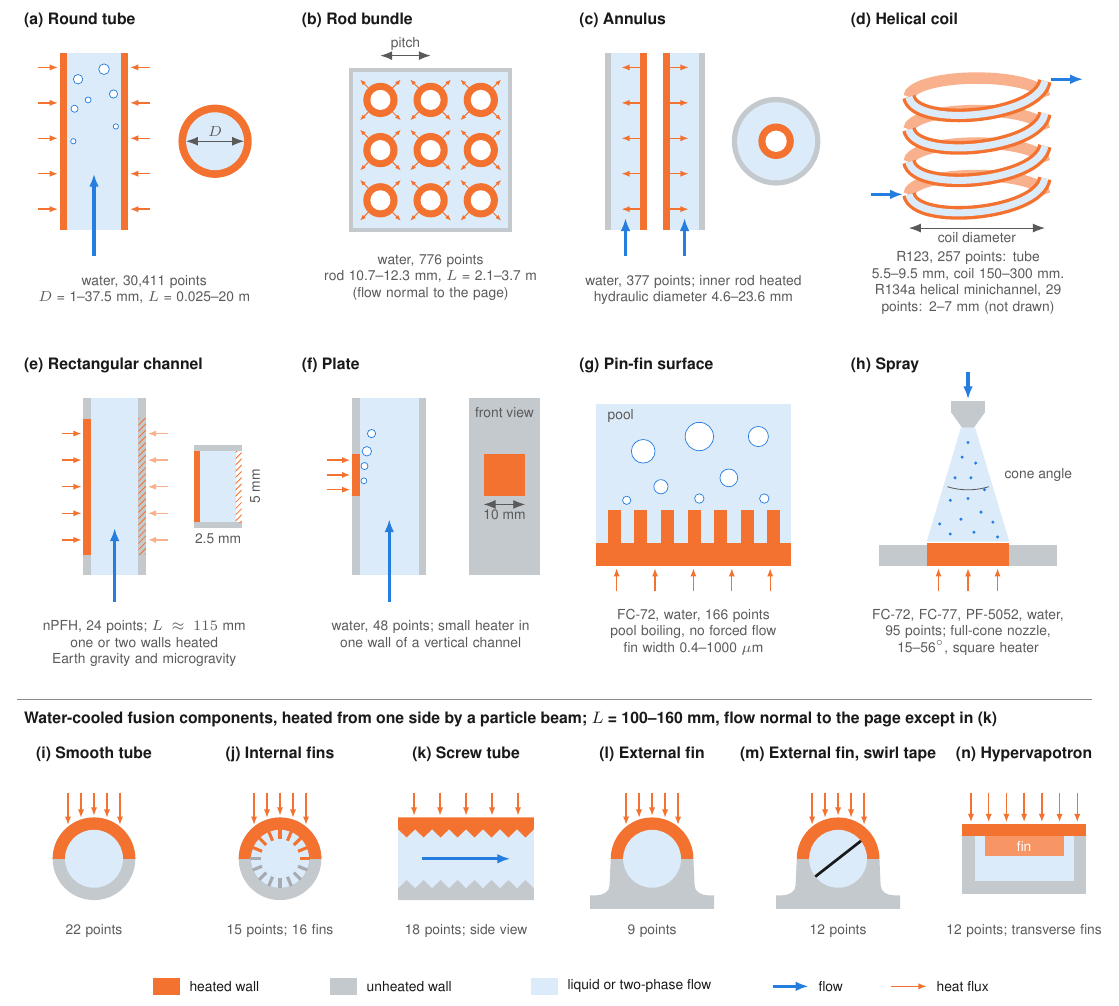}
\caption{Test sections in the multi-fluid database, not to scale. Hatching in (e) marks the second heated wall of the double-sided tests. The drawings follow the database \cite{chfpt} and the original reports for the rectangular channel \cite{fbce,fbceiss}, the plate \cite{casl}, the spray \cite{visaria} and the fusion components \cite{jaeri}. $D$: inner diameter; $L$: heated length.}\label{fig:geom}\end{figure}

Figure~\ref{fig:geom} shows the test sections. They differ not only in shape but also in the heating condition. Heat enters over the whole wall in the round tubes and coils, only through the rods or the inner wall in the bundles and annuli, and from one side in the fusion components, for which the incident heat flux is recorded. The pin-fin surfaces and the sprays have no channel mass flux. The table given to the models describes these differences only by the geometry and orientation labels and a few dimensions.

\subsection{Water-tube database}
Three benchmarks use the 24,579 NRC points for water in uniformly heated round tubes (Table~\ref{tab:water}). They are grouped by 60 reference identifiers, and in this study one identifier is called a source. A source is a publication or a compilation and not necessarily one test rig. Table~\ref{tab:src} in the Appendix lists the 36 sources with at least 100 points. Only 258 points (1.05\%) have a two-phase inlet, $\xin>0$, and three sources contribute 235 of them. After taking the logarithms of $D$, $L$, $P$, $G$ and CHF and scaling $\dhin$ by 500\,kJ\,kg$^{-1}$, 1,227 rows were within 0.01 in every variable of a row from a different source.

\begin{table}[t]\centering\small
\caption{Range (median) of the water-tube database.}\label{tab:water}
\resizebox{\textwidth}{!}{\begin{tabular}{@{}lccc@{}}\toprule
 & All points & $\xin\le0$ & $\xin>0$ \\ \midrule
Points & 24,579 & 24,321 & 258 \\
Sources & 60 & 60 & 9 \\
Diameter $D$ (mm) & 2--16 (8.11) & 2--16 (8.07) & 3.94--15.2 (15.1) \\
Heated length $L$ (m) & 0.05--20 (2) & 0.05--20 (2) & 0.98--5.14 (2.46) \\
$L/D$ & 25--2,484 (221) & 25--2,484 (225) & 107--803 (176) \\
Pressure $P$ (MPa) & 0.1--20 (9.8) & 0.1--20 (9.8) & 0.113--10.3 (5.01) \\
Mass flux $G$ (kg\,m$^{-2}$\,s$^{-1}$) & 8.2--7,964 (1,597) & 8.2--7,964 (1,595) & 49--6,795 (2,188) \\
Inlet subcooling $\dhin$ (kJ\,kg$^{-1}$) & $-1,211$ to $1,644$ (439) & 0--1,644 (443) & $-1,211$ to $-2$ ($-$267) \\
Inlet quality $\xin$ & $-2.62$ to $0.80$ ($-$0.31) & $-2.62$ to $0.00$ ($-$0.32) & 0.00--0.80 (0.17) \\
Exit quality $x_{\mathrm{out}}$ & $-0.50$ to $1.00$ (0.33) & $-0.50$ to $1.00$ (0.33) & 0.16--0.99 (0.53) \\
CHF (MW\,m$^{-2}$) & 0.05--16.3 (1.42) & 0.05--16.3 (1.43) & 0.084--2.4 (0.805) \\
\bottomrule\end{tabular}}\end{table}

\subsection{Errors and doubtful entries in the multi-fluid database}\label{sec:errors}
\begin{table}[t]\centering\footnotesize
\caption{Entries of the released multi-fluid database that differ from their source or are doubtful.}\label{tab:err}
\begin{tabularx}{\textwidth}{@{}P{2.9cm}rrYP{4.1cm}@{}}\toprule
Rows & Total & Held out & Finding & Evidence \\ \midrule
Zenkevich 1971 tubes & 282 & 63 & Columns shifted by one: the mass flux is zero, the subcooling column holds the mass flux, and the CHF column holds the subcooling & All 282 rows match the NRC table once the shift is undone; the LUT error is then 4.9\% \\
OECD/NEA tubes & 95 & 31 & Inlet subcooling of exactly zero & LUT overpredicts CHF by up to a factor of 33 \\
Rod bundles & 2 & 2 & CHF of 12 and 40\,kW\,m$^{-2}$ at 11 and 35\,kg\,m$^{-2}$\,s$^{-1}$ & Possible values at low flow, but they dominate the mean of the domain \\
Fusion tubes & 76 & 22 & Diameter of 12\,mm instead of 7\,mm, and of 10 and 15\,mm instead of 7 and 12\,mm (screw tubes) & Tables 2--7 of the original report \cite{jaeri} \\ \bottomrule
\end{tabularx}\end{table}
It is noted that the points with the largest errors were similar for all models. Therefore, the database was compared with its sources (Table~\ref{tab:err}). The most serious case is a set of 282 rows from the NRC table, in which the values are displaced by one column. The recorded CHF of these rows is actually the inlet subcooling. The other 24,141 NRC rows agreed well with the NRC table. On the other hand, the rows with zero subcooling and the two rod-bundle rows are doubtful but not proven to be wrong, so they were treated as a separate group.

CHF-PT was trained and tested on these rows. In the main comparison the released database was kept as it is, so that all results refer to the same data. The comparison was then repeated without the 63 displaced held-out rows, without the 96 held-out rows of the first three groups, and after correcting the first and last groups in both the training and the held-out data.

\section{Methods}
\subsection{In-context prediction}
A conventional model learns from the CHF data $\mathcal{D}=\{(\mathbf{x}_i,q_i)\}$ by adjusting its weights, $\theta^{*}=\arg\min_{\theta}\sum_i \ell\left(f_{\theta}(\mathbf{x}_i),q_i\right)$, and then predicts $f_{\theta^{*}}(\mathbf{x}^{*})$ for a new condition $\mathbf{x}^{*}$. In contrast, a tabular foundation model takes the data themselves as input:
\begin{equation}
p\left(\ln q^{*}\,\middle|\,\mathbf{x}^{*},\mathcal{D}\right)\approx f_{\theta_0}\left(\mathbf{x}^{*};\,\mathcal{D}\right),\qquad
\theta_0=\arg\min_{\theta}\;\mathrm{E}_{\mathcal{T}}\left[-\ln f_{\theta}\left(y^{*}\,\middle|\,\mathbf{x}^{*},\mathcal{D}_{\mathcal{T}}\right)\right].
\end{equation}
where $\theta_0$ represents the weights fixed by the developer on a very large number of tables $\mathcal{T}$, each of which is divided into known rows $\mathcal{D}_{\mathcal{T}}$ and a row to predict. Equation (1) describes the general concept for models that return a distribution; the actual training loss differs between the models. For synthetic tables drawn from a prior over functions, this training approximates Bayesian inference under that prior \cite{muller}. Because the output is a distribution, an interval is obtained together with the prediction. Adding an experiment means adding a row to $\mathcal{D}$.

\subsection{General-purpose foundation models}\label{sec:fm}
Table~\ref{tab:fms} lists the nine models, and Table~\ref{tab:soft} in the Appendix gives the exact versions. The released regression weights were used without any change. The 22,600 training points were supplied as context, and the 9,671 held-out points were the queries. There are two exceptions. TabPFN v2 used 10,000 randomly chosen training points in each run, because it was released for tables of up to this size \cite{tabpfn} and the full context did not fit into the GPU memory. The package of Mitra-2 reads at most 8,192 context rows for each batch of queries. When all context rows were read, its macro MAPE on the held-out points decreased from 18.8\% to 14.8\%, whereas its micro MAPE was almost the same, so the results in this paper underestimate it in the small domains.

All models received the same table with the 58 columns of the CHF-PT feature set (Table~\ref{tab:inputs}). Cells that do not apply to a geometry are empty. The exit quality is not among the inputs, because it contains the CHF through the heat balance. The target is $\ln q$, and the default point prediction of each package was transformed by the exponential function without a bias correction.

\begin{table}[t]\centering\footnotesize
\caption{Input columns of the multi-fluid benchmark, taken from Ref.~\cite{chfpt}.}\label{tab:inputs}
\begin{tabularx}{\textwidth}{@{}P{3.4cm}rY@{}}\toprule
Group & Columns & Content \\ \midrule
Operating conditions & 7 & pressure, inlet temperature, inlet subcooling (K and kJ\,kg$^{-1}$), mass flux, gravity, microgravity flag \\
Saturated properties & 7 & liquid and vapor density, latent heat, surface tension, liquid viscosity, heat capacity and conductivity \\
Derived quantities & 11 & reduced pressure, density ratio, liquid Prandtl number, capillary length, subcooling over latent heat, gravity ratio, Reynolds, Weber, Bond and confinement numbers, $L/D$ \\
General dimensions & 2 & characteristic length, heated length \\
Geometry-specific dimensions & 24 & tube (1), annulus (2), plate (1), rectangular channel (1), rod bundle (3), helical coil (6, including the Dean number), pin fins (7), spray (3) \\
Labels & 7 & fluid, fluid family, geometry, orientation; fin shape, fin array and surface material \\ \midrule
Correlation values & 3 & Zuber, Bowring and Bo--We values; used by CHF-PT and by the conventional models and networks \\ \bottomrule
\end{tabularx}\end{table}

\begin{table}[t]\centering\footnotesize\setlength{\tabcolsep}{4pt}
\caption{General-purpose tabular foundation models tested. Weights: number of parameters in the released regression checkpoint. Form: number of input columns chosen on the validation partition (58: plain table, 61: with three correlation values).}\label{tab:fms}
\begin{tabularx}{\textwidth}{@{}P{3.3cm}P{2.3cm}rP{1.7cm}cY@{}}\toprule
Model & Developer & Weights ($10^6$) & Pre-training tables & Form & License of the weights \\ \midrule
Nori 1.5 \cite{nori} & Synthefy & 62.6 & synthetic & 58 & Apache 2.0 \\
Kumo Tabular, large \cite{kumo} & NVIDIA & 215.7 & synthetic & 58 & OpenMDW 1.1 \\
EXAONE Tabular 1.0 \cite{exaone} & LG AI Research & 21.1 & synthetic & 61 & EXAONE license, research use \\
TabPFN-3 \cite{tabpfn3} & Prior Labs & 58.3 & synthetic & 58 & non-commercial \\
TabFM 1.1 \cite{tabfm} & Google & 412.3 & synthetic & 58 & non-commercial \\
TabICLv2 \cite{tabicl} & Inria & 28.5 & synthetic & 58 & BSD 3-clause \\
Mitra-2 \cite{mitra} & Amazon & 76.7 & synthetic & 58 & Apache 2.0 \\
TabDPT 1.3 \cite{tabdpt} & Layer 6 AI & 63.0 & real & 58 & Apache 2.0 \\
TabPFN v2 \cite{tabpfn} & Prior Labs & 11.1 & synthetic & 61 & Apache 2.0 with attribution clause \\ \bottomrule
\end{tabularx}\end{table}

Two choices were made on the validation partition: whether to add the three correlation values used by CHF-PT (Zuber, Bowring and a Bo--We flow-scaling term) as input columns, and whether to predict $\ln q$ or the residual to the Zuber correlation. Seven of the nine models performed best with the plain table (Table~\ref{tab:fms}), and no model performed best with the residual target.

Eight of the nine models were pre-trained on synthetic tables only, so the CHF data cannot have entered their weights. TabDPT was pre-trained on real tables, and it could not be verified whether public CHF tables were included.

\subsection{Selected model}
\begin{figure}[t]\centering\includegraphics[width=\textwidth]{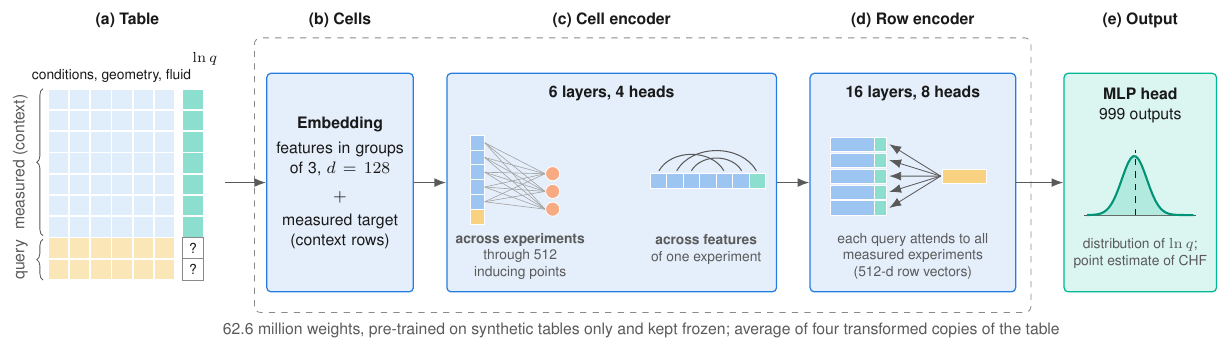}
\caption{Architecture of Nori 1.5 applied to CHF. Block numbers and sizes were read from the released checkpoint \cite{nori}.}\label{fig:arch}\end{figure}

Nori 1.5 had the lowest validation macro MAPE, and therefore it represents the general-purpose route in the detailed comparisons. As shown in Fig.~\ref{fig:arch}, each cell is embedded, and the measured target is added to the context rows. A six-layer encoder combines attention across experiments with attention across the features of one experiment. Subsequently, a 16-layer encoder lets each query attend to all measured experiments. This step replaces training: the prediction is conditioned on the CHF points in the context. Finally, a small network returns 999 outputs that describe the distribution of $\ln q$. The predictions are averaged over four transformed copies of the table, and the released pipeline gave identical results for all five seeds.

\subsection{Comparison models}
\begin{itemize}
\item \textbf{CHF-PT.} The test values were calculated from the released predictions of its five seeds \cite{chfpt}. For the results on all 9,671 held-out points, the released weights were run on the released table. On the test points, this run gave a higher MAPE than the released predictions (8.4\% against 7.5\%). The difference comes only from the 157 test points of the two OECD/NEA sets, for which the input values in the released table are probably not those used for the released predictions. The influence of this choice is given in Section~\ref{sec:overall}.
\item \textbf{Conventional models.} Ridge regression, $k$-nearest neighbors, support vector regression, a Gaussian process, random forest \cite{rf}, extra trees \cite{et}, XGBoost \cite{xgb}, LightGBM \cite{lgbm} and CatBoost \cite{catboost}.
\item \textbf{Deep networks.} MLP, ResNet and FT-Transformer \cite{ftt}, TabM \cite{tabm} and RealMLP, all from the pytabkit library \cite{pytabkit}, with early stopping on the validation partition.
\item \textbf{Published baselines.} The values reported with CHF-PT for an ANN, a Transformer, XGBoost, LightGBM and XGBoost with a Zuber residual.
\end{itemize}
All conventional models and networks received the correlation values as inputs. Their settings, including the target form, were chosen on the validation macro MAPE with the budget of Ref.~\cite{chfpt}, namely 30 trials of a tree-structured Parzen estimator \cite{optuna}. Table~\ref{tab:space} in the Appendix gives the search ranges and the number of different settings evaluated. Each model was then run with five seeds, except the deterministic ones.

\subsection{Metrics and statistics}
The metrics are defined as follows:
\begin{equation}
\mathrm{MAPE}=\frac{1}{N}\sum_{i=1}^{N}\left|\frac{q_{\mathrm{pred},i}}{q_{\mathrm{meas},i}}-1\right|,\qquad
\mathrm{rRMSE}=\sqrt{\frac{1}{N}\sum_{i=1}^{N}\left(\frac{q_{\mathrm{pred},i}}{q_{\mathrm{meas},i}}-1\right)^{2}} .
\end{equation}
where $N$, $q_{\mathrm{pred}}$ and $q_{\mathrm{meas}}$ represent the number of points and the predicted and measured CHF, respectively. Following Ref.~\cite{chfpt}, the MAPE is averaged over all points (micro) and over the 19 fluid--geometry domains (macro).

The 95\% intervals of the differences between two models were obtained by a paired bootstrap over publications with 5,000 resamples, because points from one publication are not independent \cite{cameron}. Both models were evaluated on the same resample, and the 2.5 and 97.5 percentiles were taken. A domain that was absent from a resample was left out of its macro average. The test numbers and CHF values contained in the reference strings of the database were removed before the points were grouped. The held-out set has 93 publications and the test set has 85. Twelve of the 19 domains come from a single publication, so the macro intervals are wide.

The values are reported for the 3,219 test points and for all 9,671 held-out points. The larger set gives three times as many points in the small domains, but it includes the validation points, on which the settings and the models were selected. Therefore, the test set is the independent comparison, and the pooled held-out set is used for the analysis of the domains and operating ranges.

\subsection{Prediction intervals and parametric trends}\label{sec:uqmethod}
Nori returns 999 quantiles of $\ln q$. The 5\% and 95\% quantiles, $\ell_{05}$ and $\ell_{95}$, give a 90\% interval, which was used as released and after conformal calibration \cite{cqr,conformal}. For each of the $n=3{,}225$ calibration points, the score $s_i=\max(\ell_{05,i}-\ln q_i,\ \ln q_i-\ell_{95,i})$ was calculated. The calibrated interval is $[\ell_{05}-Q,\ \ell_{95}+Q]$ in $\ln q$, where $Q$ is the $\lceil0.9(n+1)\rceil$-th smallest score, namely the 2,904th. CHF-PT was calibrated on the same points, and its intervals were taken from the released files.

Two tests were conducted to confirm whether the predictions vary with the operating conditions as expected. First, one variable was changed while the others were kept at values where many measurements exist. Second, the mass flux, heated length, inlet subcooling and diameter were each changed by $\pm10$\% around 600 randomly chosen held-out water-tube points, and the local sensitivity $\partial\ln q/\partial\ln z$ was calculated by the central difference $\ln(q_{1.1z}/q_{0.9z})/\ln(1.1/0.9)$. The 600 points were chosen from those with an inlet subcooling above 50\,kJ\,kg$^{-1}$, an inlet temperature above 40\,$^\circ$C and a pressure of 0.25--17\,MPa, so all changed conditions are physically possible. All derived inputs were recalculated for each changed condition. The LUT, solved with the heat balance, is the reference.

\subsection{Further benchmarks}\label{sec:tests}
\begin{itemize}
\item \textbf{Unseen data set.} Each of the five water-tube compilations in the multi-fluid database (NRC, Li, Zhao, and OECD/NEA with uniform and with non-uniform heating) was removed from the training set in turn, and its held-out points were predicted.
\item \textbf{Unseen geometry.} Each of the seven geometry families of Ref.~\cite{chfpt} was removed, and up to 60\% of its points were then returned in steps. The other 40\% was the test set (five divisions). In this benchmark, the target was the residual to the Zuber correlation, and the context had 3,000 random tube points and all other geometries. The number of points needed for 20\% error was averaged over helical coil, pin fin, annulus, plate and rod bundle, following Ref.~\cite{chfpt}.
\item \textbf{Published configurations.} Six water-tube configurations were reconstructed from five published studies by applying their data filters, inputs and split ratios, as far as they are described. Each random split was repeated ten times. XGBoost with default settings was run on the same splits to check their difficulty.
\item \textbf{New source.} To represent data from a new test rig, each of the 36 NRC sources with at least 100 points was held out. Half of its points formed a pool from which $k=0$, 5, 20 or 50 were added to the context, and the other half was the test set (five divisions). The LUT was used as a physical anchor: ``+LUT'' models take $\ln\qlut$ as an input and predict $\ln(q/\qlut)$. XGBoost and an MLP were tuned on one half of the sources and applied to the other. The per-source rRMSE ratio of two models was averaged geometrically over the 36 sources.
\item \textbf{Independent tubes.} The same models without calibration points were applied to 1,328 uniformly heated water-tube points of the multi-fluid database that are not in the NRC table. The points with zero subcooling and the near-duplicates were removed beforehand.
\item \textbf{Two-phase inlet.} The models were tested on the 258 points with $\xin>0$. All measured points with $\xin>0$ were excluded from the training, and the three sources that contribute 235 of them were removed completely. In this experiment CHF-PT was retrained on the same rows.
\end{itemize}
The last three benchmarks need several thousand model evaluations, and therefore TabICLv2, the fastest of the foundation models, was used.

\begin{figure}[t]\centering\includegraphics[width=\textwidth]{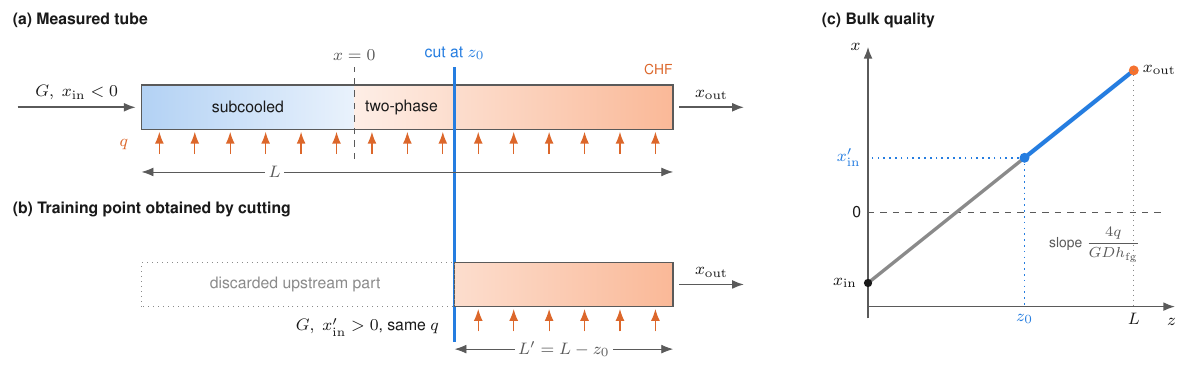}
\caption{Tube-truncation augmentation for the two-phase inlet benchmark.}\label{fig:cut}\end{figure}

For the two-phase inlet, a physics-based augmentation was also tested (Fig.~\ref{fig:cut}). In a uniformly heated tube, the part downstream of the position $z_0$ can be regarded as a separate experiment:
\begin{equation}
L'=L-z_0,\qquad \xin'=\xin+\frac{4qz_0}{GD\hfg},\qquad q'=q,\qquad \xout'=\xout .
\end{equation}
where the prime represents the shortened tube. The inlet quality follows from the heat balance. On the other hand, $q'=q$ is an additional assumption, namely that the upstream history has a negligible effect on CHF. Cutting past bulk saturation gives synthetic training points with $\xin'>0$. Up to 20\% of the training rows were cut at a random $z_0$ that leaves $L'/D\ge20$. As a control, the same fraction was cut before saturation.

\section{Results on the full multi-fluid database}
\subsection{Overall accuracy}\label{sec:overall}
\begin{figure}[t]\centering\includegraphics[width=\textwidth]{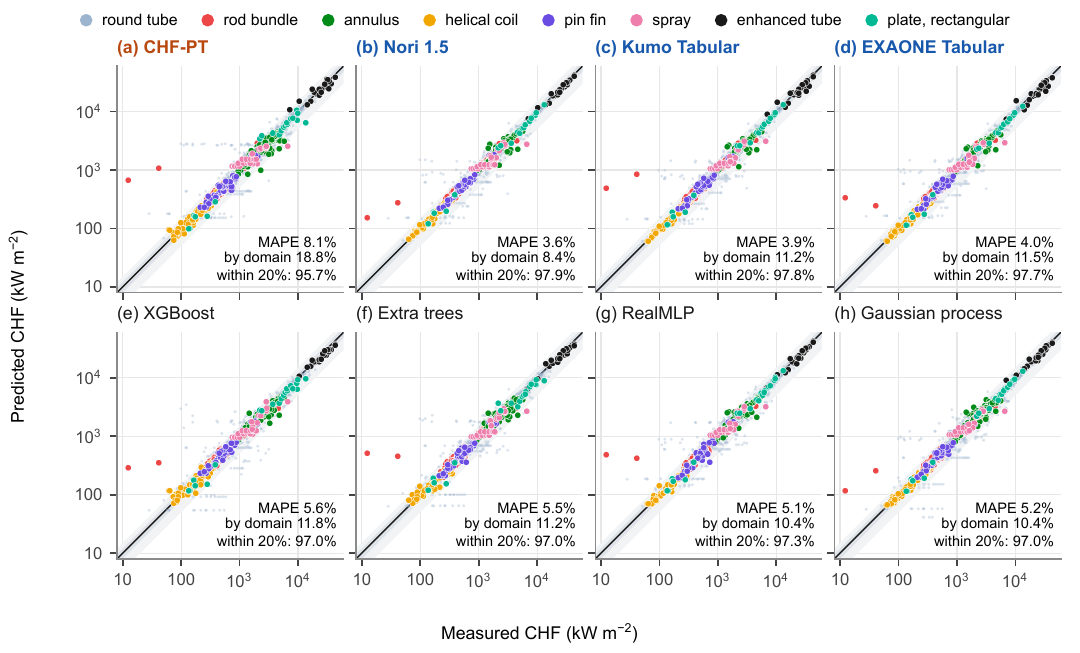}
\caption{Predicted and measured CHF for all 9,671 held-out points. Blue titles: general-purpose foundation models; orange: CHF-PT; black: conventional and deep-learning models. The seed with the median error is shown; the numbers are means over five seeds. Bands mark $\pm20\%$ and $\pm50\%$.}\label{fig:parity}\end{figure}

\begin{figure}[t]\centering\includegraphics[width=.70\textwidth]{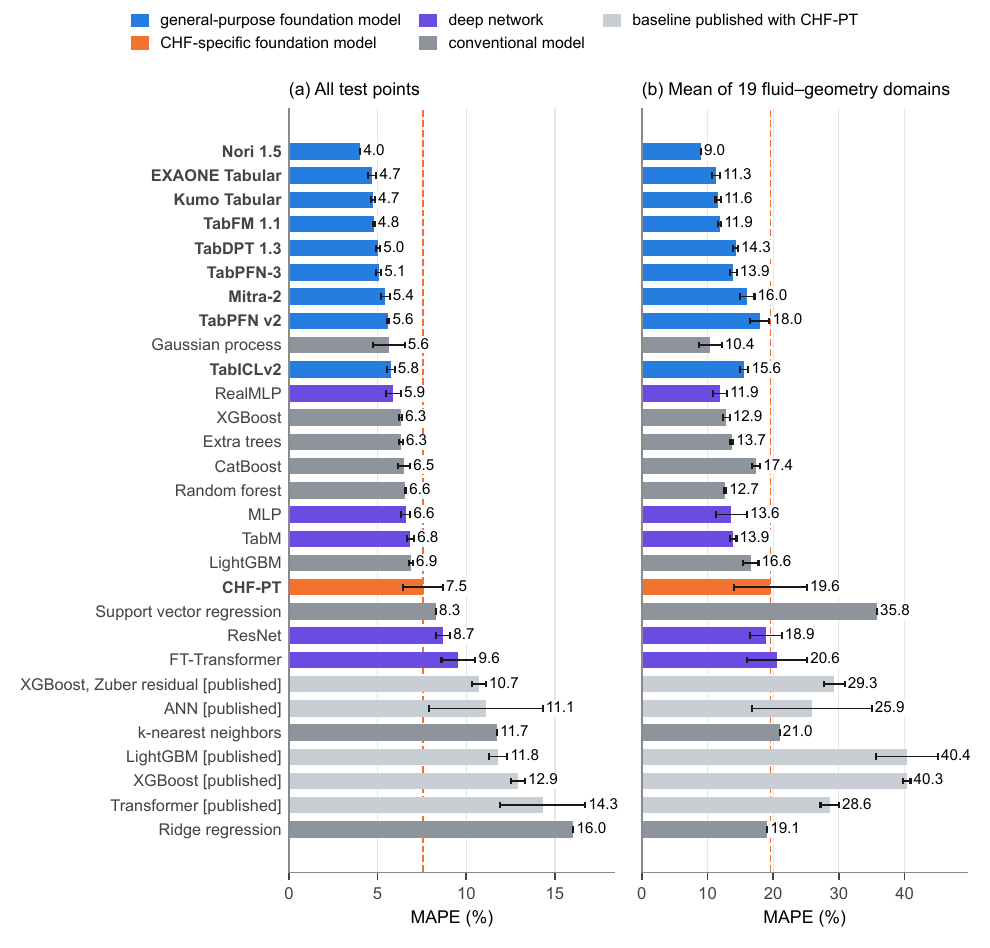}
\caption{MAPE of all models on the 3,219 test points: (a) all points and (b) mean of the 19 domains. Bars show the standard deviation over seeds, which does not include the sampling uncertainty. The dashed line marks CHF-PT.}\label{fig:rank}\end{figure}

\begin{table}[tp]\centering\footnotesize\setlength{\tabcolsep}{4.5pt}
\caption{All models on the CHF-PT partitions. MAPE in \%, mean $\pm$ standard deviation over seeds (omitted below 0.05). $^{a}$\,Number of the 19 domains with a lower error than CHF-PT.}\label{tab:main}
\begin{tabular}{@{}lccccccc@{}}\toprule
 & \multicolumn{2}{c}{Test (3,219)} & \multicolumn{4}{c}{All held-out points (9,671)} & $\xin>0$ (83) \\ \cmidrule(lr){2-3}\cmidrule(lr){4-7}\cmidrule(l){8-8}
Model & micro & macro & micro & macro & within 20\% & domains$^{a}$ & rRMSE \\ \midrule
\multicolumn{8}{@{}l}{\emph{General-purpose foundation models (frozen)}}\\
\textbf{Nori 1.5} & $4.0$ & $9.0$ & $3.6$ & $8.4$ & 97.9 & 19 & 4.9 \\
Kumo Tabular & $4.7\pm0.1$ & $11.6\pm0.4$ & $3.9$ & $11.2\pm0.3$ & 97.8 & 19 & 5.3 \\
EXAONE Tabular & $4.7\pm0.2$ & $11.3\pm0.6$ & $4.0\pm0.1$ & $11.5\pm0.2$ & 97.7 & 17 & 5.1 \\
TabPFN-3 & $5.1\pm0.1$ & $13.9\pm0.5$ & $4.2\pm0.1$ & $12.9\pm0.3$ & 97.6 & 16 & 5.2 \\
TabFM 1.1 & $4.8$ & $11.9\pm0.2$ & $4.2$ & $13.7\pm0.1$ & 97.6 & 16 & 5.0 \\
TabDPT 1.3 & $5.0\pm0.1$ & $14.3\pm0.3$ & $4.5\pm0.1$ & $16.3\pm0.2$ & 97.3 & 13 & 4.7 \\
TabICLv2 & $5.8\pm0.2$ & $15.6\pm0.6$ & $4.6\pm0.1$ & $14.4\pm0.3$ & 97.7 & 16 & 6.1 \\
TabPFN v2 & $5.6\pm0.1$ & $18.0\pm1.5$ & $5.0\pm0.1$ & $18.2\pm0.6$ & 96.7 & 10 & 7.5 \\
Mitra-2 & $5.4\pm0.2$ & $16.0\pm1.1$ & $5.1\pm0.2$ & $18.8\pm0.6$ & 96.6 & 9 & 26.5 \\
\midrule
\multicolumn{8}{@{}l}{\emph{CHF-specific foundation model}}\\
CHF-PT & $7.5\pm1.1$ & $19.6\pm5.5$ & $8.1\pm1.0$ & $18.8\pm4.7$ & 95.7 & -- & 18.7 \\
\midrule
\multicolumn{8}{@{}l}{\emph{Conventional models}}\\
Gaussian process & $5.6\pm0.9$ & $10.4\pm1.7$ & $5.2\pm0.5$ & $10.4\pm1.0$ & 97.0 & 18 & 10.8 \\
Extra trees & $6.3\pm0.1$ & $13.7\pm0.2$ & $5.5$ & $11.2\pm0.1$ & 97.0 & 16 & 13.9 \\
CatBoost & $6.5\pm0.3$ & $17.4\pm0.7$ & $5.6\pm0.2$ & $17.6\pm0.5$ & 97.1 & 14 & 19.4 \\
XGBoost & $6.3\pm0.1$ & $12.9\pm0.5$ & $5.6$ & $11.8\pm0.3$ & 97.0 & 16 & 20.9 \\
Random forest & $6.6$ & $12.7\pm0.1$ & $6.0$ & $14.2\pm0.1$ & 96.1 & 15 & 18.4 \\
LightGBM & $6.9\pm0.1$ & $16.6\pm1.2$ & $6.4\pm0.1$ & $13.9\pm0.8$ & 96.9 & 16 & 21.8 \\
Support vector regression & $8.3$ & $35.8$ & $7.2$ & $28.4$ & 96.7 & 11 & 14.8 \\
k-nearest neighbors & $11.7$ & $21.0$ & $11.1$ & $20.6$ & 89.9 & 8 & 19.4 \\
Ridge regression & $16.0$ & $19.1$ & $16.0$ & $19.7$ & 81.0 & 10 & 140.0 \\
\midrule
\multicolumn{8}{@{}l}{\emph{Deep networks}}\\
RealMLP & $5.9\pm0.4$ & $11.9\pm1.0$ & $5.1\pm0.2$ & $10.4\pm0.6$ & 97.3 & 18 & 9.3 \\
MLP & $6.6\pm0.2$ & $13.6\pm2.3$ & $5.9\pm0.2$ & $13.8\pm1.7$ & 96.8 & 16 & 14.6 \\
TabM & $6.8\pm0.2$ & $13.9\pm0.5$ & $6.0\pm0.2$ & $12.5\pm0.4$ & 96.8 & 17 & 13.8 \\
ResNet & $8.7\pm0.4$ & $18.9\pm2.4$ & $7.6\pm0.2$ & $17.7\pm2.1$ & 95.8 & 11 & 18.4 \\
FT-Transformer & $9.6\pm0.9$ & $20.6\pm4.6$ & $8.1\pm0.5$ & $19.4\pm3.6$ & 95.5 & 9 & 20.0 \\
\midrule\multicolumn{8}{@{}l}{\emph{Baselines as published with CHF-PT}}\\
XGBoost, Zuber residual & $10.7\pm0.4$ & $29.3\pm1.6$ & & & & & \\
ANN & $11.1\pm3.2$ & $25.9\pm9.1$ & & & & & \\
LightGBM & $11.8\pm0.5$ & $40.4\pm4.7$ & & & & & \\
XGBoost & $12.9\pm0.4$ & $40.3\pm0.6$ & & & & & \\
Transformer & $14.3\pm2.4$ & $28.6\pm1.4$ & & & & & \\
\bottomrule\end{tabular}\end{table}

As shown in Figs.~\ref{fig:parity} and \ref{fig:rank} and Table~\ref{tab:main}, all nine general-purpose foundation models had a lower error over all points than CHF-PT, although none of them was trained or fine-tuned on CHF data. Nori 1.5, which was selected on the validation partition, was the most accurate model in both metrics. On the test points, its micro MAPE was 4.0\%, whereas that of CHF-PT was 7.5\%, which corresponds to a reduction of 47\% (95\% interval 28--62\%). Its macro MAPE was 9.0\% against 19.6\%, a reduction of 54\% or 10.6 percentage points (4.9--45.1). On all held-out points, the reductions were 56\% (46--62\%) and 55\%, respectively.

The influence of the rerun of CHF-PT was small. When its released predictions were used for the test part, its micro MAPE on all held-out points changed from 8.1\% to 7.8\%. Without the OECD/NEA sets, the micro MAPE was 2.8\% for Nori and 6.0\% for CHF-PT.

The advantage over CHF-PT does not depend on one model. All nine models had a significantly lower micro MAPE, by 24--47\% on the test points and 36--56\% on all held-out points, although the interval of TabICLv2 on the test points nearly reached zero. In macro MAPE, five of them (Nori, Kumo Tabular, EXAONE Tabular, TabFM and TabPFN-3) were significantly better on all held-out points, whereas the other four were not.

\subsection{Comparison with conventional models and deep networks}
It is noted that CHF-PT is not the strongest alternative. With the tuning budget of Ref.~\cite{chfpt} but wider search ranges, the Gaussian process, RealMLP and the tree ensembles were also more accurate than CHF-PT. For example, the macro MAPE of our XGBoost on the test points was 12.9\%, whereas the published value is 40.3\%.

Compared with these models, the advantage of the general-purpose models was smaller. In micro MAPE, eight of the nine were below every conventional model and network, both on the test points and on all held-out points. The exceptions were TabICLv2 on the test points and Mitra-2 on all held-out points, and the margin of TabPFN v2 on the test points was very small. In macro MAPE, only Nori was better than the Gaussian process, which had 10.4\% on both sets. This means that a general-purpose model is not better by default, and the choice of the model on the validation partition is important.

On all held-out points, the micro MAPE of Nori was 30\% lower than that of RealMLP (18--42\%) and 31\% lower than that of the Gaussian process (18--43\%). Its macro MAPE was 2.0 percentage points lower than both, with 95\% intervals of 1.1--11.0 and 0.5--8.6. On the smaller test set, however, the difference in macro MAPE to the Gaussian process was not significant.

\subsection{Accuracy by fluid and geometry}
\begin{figure}[tp]\centering\includegraphics[width=\textwidth]{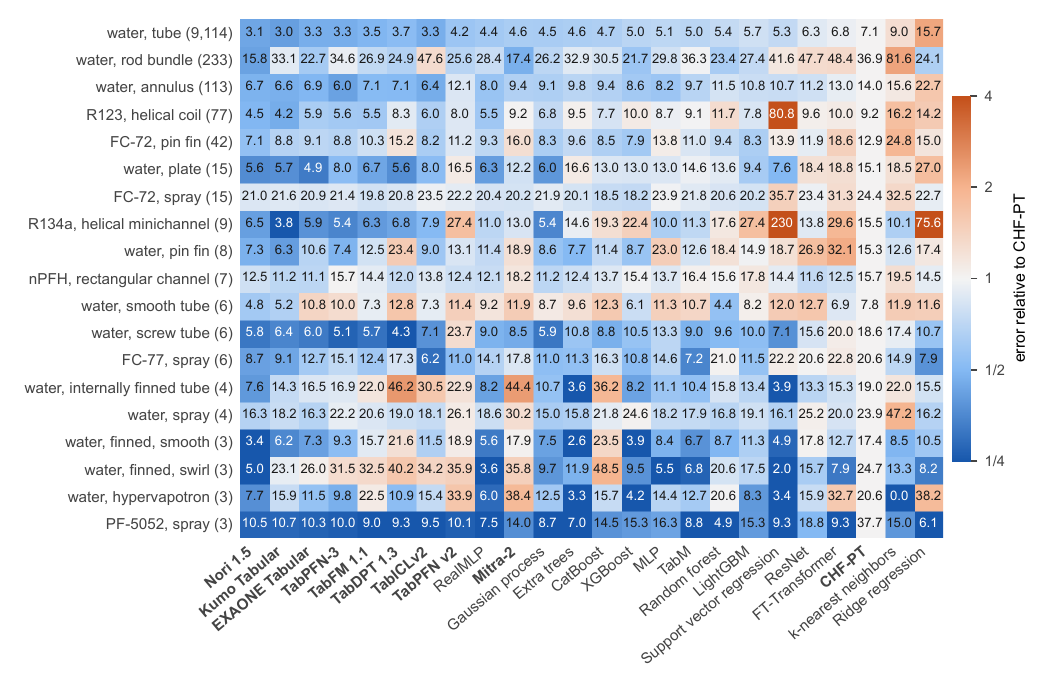}
\caption{MAPE (\%) in the 19 fluid--geometry domains for all 9,671 held-out points, averaged over seeds. Colors show the error relative to CHF-PT; blue is better. The number of held-out points is given in brackets. The error of 0.0 of $k$-nearest neighbors arises because repeated shots with the same CHF are in the training set.}\label{fig:dom}\end{figure}

On the pooled held-out set, Nori and Kumo Tabular had a lower error than CHF-PT in all 19 domains, as shown in Fig.~\ref{fig:dom}. On the test points alone, where 12 domains have only one to three points, Nori was better in 17 of the 19 domains. For water in tubes, the error of Nori was 3.1\% and that of CHF-PT was 7.1\%. In the four other domains with more than 40 points, the errors of Nori and CHF-PT were 15.8\% and 36.9\% (rod bundle), 6.7\% and 14.0\% (annulus), 4.5\% and 9.2\% (R123 helical coil) and 7.1\% and 12.9\% (FC-72 pin fin), respectively. Twelve domains have fewer than ten held-out points, so single values there should not be over-interpreted.

\subsection{Effect of the data errors}\label{sec:robust}
\begin{table}[t]\centering\small
\caption{MAPE (\%) on the held-out points with the released database, without its 63 displaced rows, without all 96 displaced or doubtful rows, and with the corrected database.}\label{tab:fix}
\begin{tabular}{@{}lcccccccc@{}}\toprule
 & \multicolumn{2}{c}{As released} & \multicolumn{2}{c}{63 rows left out} & \multicolumn{2}{c}{96 rows left out} & \multicolumn{2}{c}{Corrected$^{a}$} \\
 & \multicolumn{2}{c}{(9,671)} & \multicolumn{2}{c}{(9,608)} & \multicolumn{2}{c}{(9,575)} & \multicolumn{2}{c}{(9,638)} \\ \cmidrule(lr){2-3}\cmidrule(lr){4-5}\cmidrule(lr){6-7}\cmidrule(l){8-9}
Model & micro & macro & micro & macro & micro & macro & micro & macro \\ \midrule
\textbf{Nori 1.5} & 3.6 & 8.4 & 3.2 & 8.4 & 2.3 & 8.0 & 2.3 & 7.9 \\
CHF-PT & 8.1 & 18.8 & 7.7 & 18.7 & 5.0 & 17.2 & 5.4 & 20.1 \\
Extra trees & 5.5 & 11.2 & 5.1 & 11.2 & 3.5 & 9.9 & 3.5 & 9.8 \\
XGBoost & 5.6 & 11.8 & 5.2 & 11.8 & 3.6 & 11.0 & 3.6 & 11.0 \\
\bottomrule
\end{tabular}\\[3pt]\begin{minipage}{12.5cm}\footnotesize $^{a}$ Displaced rows and fusion-tube diameters corrected in all partitions; the 33 other doubtful held-out rows are left out. Tree ensembles were refitted and CHF-PT was retrained with its released code (three seeds); Nori received the corrected table as context.\end{minipage}\end{table}
The advantage over CHF-PT did not come from the faulty rows (Table~\ref{tab:fix}). When all 96 rows were left out, the micro MAPE was 2.3\% for Nori and 5.0\% for CHF-PT, a reduction of 55\% (51--59\%), and all nine general-purpose models still had a lower micro MAPE than CHF-PT. On the other hand, the order among the other models changed. Seven of the general-purpose models had 2.2--3.0\%, with the lowest value for Kumo Tabular, whereas Mitra-2 and TabPFN v2 (3.5\% and 3.6\%) were at the same level as extra trees and RealMLP (both 3.5\%).

The result was similar with the corrected database. The errors of Nori were 2.3\% and 7.9\%, and those of CHF-PT, retrained with its released code on the corrected rows, were 5.4\% and 20.1\%. The 63 held-out rows with displaced columns directly show the effect of the correction. As released, no model had a mean error below 55\% on them. After the correction, their error was 3.5\% for Nori and 7.3\% for CHF-PT.

\subsection{Accuracy over the operating range}
\begin{figure}[t]\centering\includegraphics[width=\textwidth]{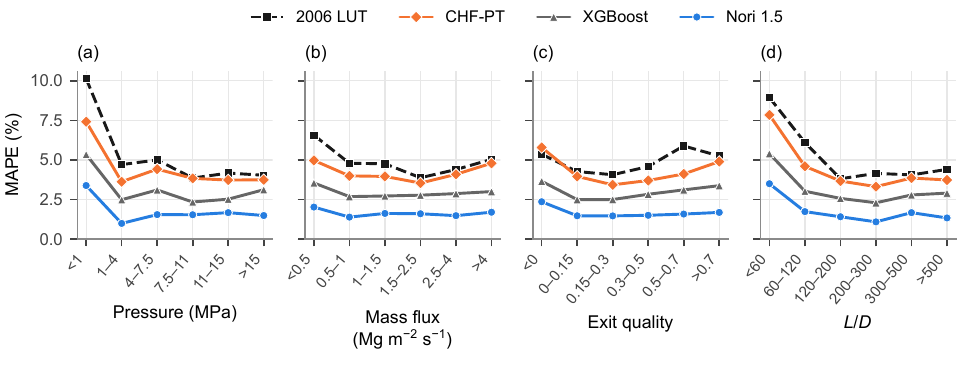}
\caption{MAPE for the held-out water-tube points against (a) pressure, (b) mass flux, (c) exit quality from the heat balance and (d) length-to-diameter ratio. Rows of Table~\ref{tab:err} and rows without heated length are excluded (8,758 points).}\label{fig:cond}\end{figure}
To confirm the accuracy over the operating range, the held-out water-tube points were divided by operating condition, as shown in Fig.~\ref{fig:cond}. Nori had a lower error than CHF-PT, XGBoost and the LUT in all 24 classes, and in each class its error was less than half of that of CHF-PT. All models showed the same tendency: the error was highest below 1\,MPa and for $L/D<60$, where CHF depends strongly on the local conditions and the measurements scatter more. The highest error in any class was 3.5\% for Nori, 7.8\% for CHF-PT and 10.1\% for the LUT, although the accuracy of the LUT is probably optimistic because it was derived from most of these data.

For the 83 held-out points with a two-phase inlet, seven of the nine foundation models had an rRMSE of 4.7--6.1\%, whereas it was 18.7\% for CHF-PT, 9.3\% for the best tuned model (RealMLP) and 12.9\% for the LUT. Mitra-2 failed with 26.5\%. It is noted that points from the same experiments were in the training set. They are removed in Section~\ref{sec:hot}.

\subsection{Prediction intervals}
\begin{table}[t]\centering\small
\caption{Prediction intervals with a nominal coverage of 90\% for the 3,219 test points. Below: share of measurements below the lower limit (nominal 5\%). Width: median of interval width over measured CHF. CHF-PT: mean of five seeds.}\label{tab:uq}
\begin{tabular}{@{}lccccccccc@{}}\toprule
 & \multicolumn{3}{c}{All (3,219)} & \multicolumn{3}{c}{Round tubes (3,039)} & \multicolumn{3}{c}{Other geometries (180)} \\ \cmidrule(lr){2-4}\cmidrule(lr){5-7}\cmidrule(l){8-10}
 & Cov. & Below & Width & Cov. & Below & Width & Cov. & Below & Width \\ \midrule
Nori 1.5, as released & 89.6 & 5.1 & 5.4 & 89.5 & 5.0 & 5.2 & 90.6 & 6.1 & 26.1 \\
Nori 1.5, calibrated & 89.3 & 5.2 & 5.4 & 89.2 & 5.1 & 5.2 & 90.6 & 6.1 & 26.0 \\
CHF-PT, calibrated \cite{chfpt} & 90.3 & 4.5 & 15.6 & 90.7 & 4.2 & 15.2 & 84.4 & 9.0 & 40.6 \\ \bottomrule
\multicolumn{10}{@{}l}{\footnotesize All values in \%.}
\end{tabular}\end{table}

\begin{figure}[t]\centering\includegraphics[width=\textwidth]{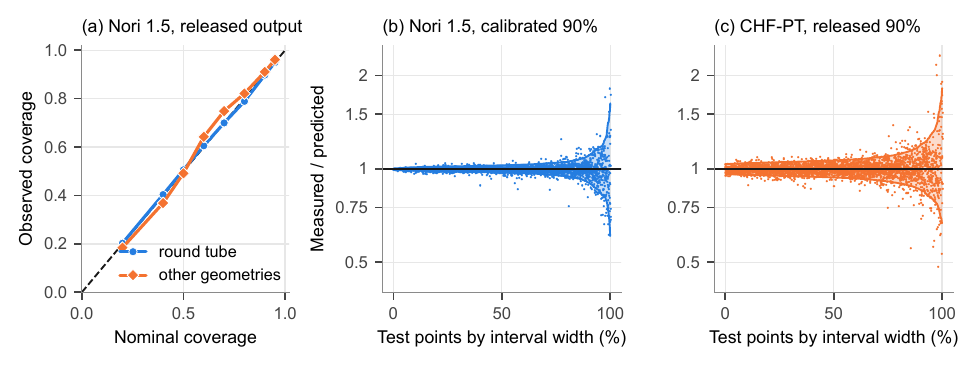}
\caption{Prediction intervals on 3,176 test points, without the 43 displaced or doubtful test rows of Table~\ref{tab:err}. (a) Observed against nominal coverage of the released Nori output. (b,c) Measured over predicted CHF for the calibrated intervals of Nori and CHF-PT (seed with the median error), sorted by relative interval width; bands show the running median of the 90\% limits.}\label{fig:uq}\end{figure}

From the design point of view, the lower limit of CHF is as important as the best estimate. The intervals of Nori were reliable without any adjustment, as shown in Table~\ref{tab:uq} and Fig.~\ref{fig:uq}. The nominal 90\% interval contained 89.6\% of the test points, and the conformal calibration changed almost nothing.

The intervals were also much narrower than those of CHF-PT. The median width relative to the measured CHF was 5.4\% for Nori and 15.6\% for CHF-PT at nearly the same coverage. For the 180 points of the geometries other than round tubes, the CHF-PT intervals contained only 84.4\%, whereas those of Nori contained 90.6\%. However, the coverage applies only to data that resemble the context, and a random split cannot show how it changes for a new rig.

\subsection{Parametric trends}
\begin{figure}[tp]\centering\includegraphics[width=\textwidth]{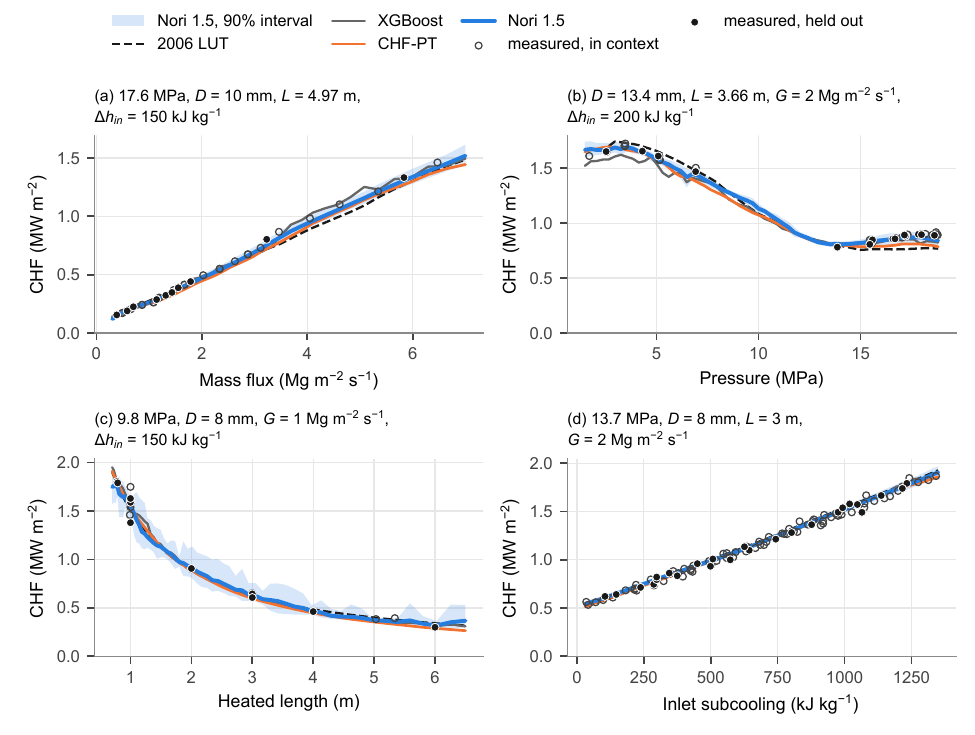}
\caption{Predicted CHF for water in round tubes when one variable is changed, with measurements at nearly the same conditions (within 3--4\% in $P$, $D$, $L$ and $G$ and 25\,kJ\,kg$^{-1}$ in $\dhin$). CHF-PT: geometric mean of five seeds.}\label{fig:trends}\end{figure}

\begin{table}[t]\centering\small
\caption{Local sensitivity $\partial\ln q/\partial\ln z$ at 600 held-out water-tube conditions: median (interquartile range), and share of conditions in \% where the sign agrees with the LUT. Conditions with a LUT sensitivity below 0.05 in magnitude are left out of the sign comparison, which leaves 600, 600, 586 and 582 conditions, respectively.}\label{tab:sens}
\resizebox{\textwidth}{!}{\begin{tabular}{@{}lcccccccc@{}}\toprule
 & \multicolumn{2}{c}{Mass flux} & \multicolumn{2}{c}{Heated length} & \multicolumn{2}{c}{Inlet subcooling} & \multicolumn{2}{c}{Diameter} \\ \cmidrule(lr){2-3}\cmidrule(lr){4-5}\cmidrule(lr){6-7}\cmidrule(l){8-9}
Model & Median & Sign & Median & Sign & Median & Sign & Median & Sign \\ \midrule
2006 LUT & $0.62$ ($0.46$, $0.75$) & -- & $-0.71$ ($-0.84$, $-0.57$) & -- & $0.32$ ($0.19$, $0.51$) & -- & $0.57$ ($0.37$, $0.76$) & -- \\
\textbf{Nori 1.5} & $0.58$ ($0.43$, $0.71$) & 99 & $-0.46$ ($-0.60$, $-0.31$) & 99 & $0.31$ ($0.12$, $0.51$) & 97 & $0.49$ ($0.31$, $0.61$) & 97 \\
CHF-PT & $0.62$ ($0.47$, $0.74$) & 100 & $-0.75$ ($-0.88$, $-0.60$) & 100 & $0.32$ ($0.18$, $0.52$) & 100 & $0.62$ ($0.44$, $0.76$) & 97 \\
Extra trees & $0.54$ ($0.37$, $0.69$) & 99 & $-0.67$ ($-0.80$, $-0.52$) & 100 & $0.29$ ($0.13$, $0.50$) & 96 & $0.56$ ($0.34$, $0.69$) & 95 \\
XGBoost & $0.59$ ($0.42$, $0.72$) & 99 & $-0.72$ ($-0.88$, $-0.52$) & 100 & $0.33$ ($0.16$, $0.51$) & 96 & $0.59$ ($0.35$, $0.76$) & 95 \\
\bottomrule\end{tabular}}\end{table}

Figure~\ref{fig:trends} shows the predicted CHF when one variable is changed. Nori agreed well with the measurements and reproduced the known trends: CHF increases almost linearly with the mass flux and subcooling, decreases with the heated length, and has a maximum at 3--4\,MPa for a fixed inlet subcooling. On the other hand, the curves of XGBoost showed steps, which are typical of tree models.

Over the 600 conditions, the sign of the Nori sensitivities agreed with that of the LUT in 97--99\% of the cases (Table~\ref{tab:sens}). The magnitudes agreed well for the mass flux and subcooling. Interestingly, the effect of the heated length was underestimated by Nori: the median sensitivity was $-0.46$, whereas it was $-0.71$ for the LUT and $-0.75$ for CHF-PT. This is probably because the heated length has only a few distinct values in most experiments (Fig.~\ref{fig:trends}c). Therefore, the local derivatives of the foundation model, in particular with respect to the length, should be checked before they are used, for example in an optimization.

\subsection{Which inputs are needed}
\begin{table}[t]\centering\small
\caption{MAPE (\%) of Nori 1.5 with parts of the input table removed; 9,575 held-out points without the faulty and doubtful rows. $^{a}$\,Mean over the points of the round tubes and of all other geometries. $^{b}$\,The 7 and 11 columns of these groups in Table~\ref{tab:inputs} and the Dean number of the helical coils.}\label{tab:abl}
\begin{tabular}{@{}lrcccc@{}}\toprule
Input & Columns & micro & macro & tubes$^{a}$ & others$^{a}$ \\ \midrule
All 58 columns & 58 & 2.3 & 8.0 & 1.9 & 7.6 \\
Without saturated properties and derived quantities$^{b}$ & 39 & 2.2 & 7.9 & 1.9 & 7.5 \\
Without labels & 51 & 2.3 & 12.0 & 1.9 & 8.0 \\
Without geometry-specific dimensions & 34 & 2.4 & 11.9 & 1.9 & 9.9 \\
\bottomrule\end{tabular}\end{table}

To confirm which columns of the table are needed, groups of columns were removed and the prediction with Nori was repeated (Table~\ref{tab:abl}). Without the saturated properties and all derived quantities, including the dimensionless numbers, the error did not increase. This means that a user does not have to prepare fluid properties or correlations, apart from the saturation state for the inlet subcooling, at least for fluids that are already in the context. On the other hand, the labels and the geometry-specific dimensions could not be removed. Without either of them, the macro MAPE increased from 8.0\% to about 12\%, whereas the round tubes were not affected. Therefore, a new geometry should be described by its own dimensions and label.

\section{Results of the further benchmarks}
\subsection{Unseen data set}
\begin{table}[t]\centering\small
\caption{MAPE (\%) for the 9,114 held-out water-tube points when the complete data set they come from is absent from training. OECD/NEA: uniform and non-uniform heating together. One run per model; TabPFN v2 was not included. CHF-PT: published values \cite{chfpt}.}\label{tab:lodo}
\begin{tabular}{@{}lcccccc@{}}\toprule
 & \multicolumn{2}{c}{All (9,114)} & NRC & Li & Zhao & OECD/NEA \\ \cmidrule(lr){2-3}
Model & mean & median & (7,290) & (957) & (394) & (473) \\ \midrule
\textbf{Nori 1.5} & 12.9 & 5.6 & 12.1 & 9.1 & 5.4 & 37.7 \\
EXAONE Tabular & 14.6 & 6.6 & 15.1 & 10.5 & 4.7 & 23.0 \\
TabPFN-3 & 15.4 & 5.9 & 16.0 & 11.4 & 4.6 & 22.9 \\
Kumo Tabular & 15.8 & 5.6 & 16.3 & 12.6 & 6.0 & 22.0 \\
TabFM 1.1 & 16.2 & 5.7 & 16.1 & 12.3 & 4.4 & 35.3 \\
TabDPT 1.3 & 16.9 & 6.5 & 17.7 & 11.9 & 5.1 & 24.1 \\
TabICLv2 & 17.7 & 6.8 & 18.8 & 11.6 & 4.3 & 24.1 \\
Mitra-2 & 18.0 & 6.7 & 18.5 & 11.9 & 5.7 & 31.7 \\
\midrule
CHF-PT \cite{chfpt} & 15.4 & 8.6 & 13.4 & -- & -- & -- \\ \midrule
Extra trees & 22.7 & 10.7 & 22.3 & 33.8 & 6.5 & 20.3 \\
LightGBM & 22.8 & 13.5 & 21.7 & 37.1 & 9.8 & 21.5 \\
RealMLP & 22.9 & 13.0 & 22.9 & 29.4 & 7.3 & 22.4 \\
CatBoost & 26.1 & 13.1 & 24.4 & 48.7 & 9.0 & 20.8 \\
XGBoost & 30.3 & 13.7 & 29.6 & 50.7 & 7.1 & 19.6 \\
Gaussian process & 31.9 & 11.5 & 35.8 & 15.6 & 6.2 & 25.2 \\
\bottomrule\end{tabular}\end{table}

An unseen data set is a harder test than a random split, because its laboratory and a part of its operating range are new. As presented in Table~\ref{tab:lodo}, Nori again had the lowest error over all points: 12.9\%, compared with a published 15.4\% for CHF-PT on the same points. This difference could not be tested for significance, because the predictions of CHF-PT for this test are not published. Without the 94 displaced or doubtful rows, the error of Nori was 10.9\%.

This benchmark separates the foundation models from the models without pre-training. All eight general-purpose models tested here had a lower error (12.9--18.0\%) than each of the six tuned models (22.7--31.9\%). It is noted that the Gaussian process, the best tuned model on the random test set, had the highest error of all. The error of Nori was 43\% lower than that of extra trees (95\% interval 24--55\%) and 60\% lower than that of the Gaussian process (40--70\%). CHF-PT also transferred better than the tuned models.

The NRC set accounts for 80\% of these points. When the four columns of Table~\ref{tab:lodo} are averaged with equal weight, the errors are 13.3--17.0\% for the general-purpose models and 20.5--26.8\% for the tuned models, so the separation of the two groups remains. However, the order within the first group changes: EXAONE Tabular is the best (13.3\%), and Nori has 16.1\% because of its high error for the OECD/NEA sets, which is caused by the 31 points with zero subcooling (Table~\ref{tab:err}). Without them, its error for these sets decreases from 37.7\% to 9.3\%.

\subsection{Unseen geometry}
\begin{figure}[t]\centering\includegraphics[width=\textwidth]{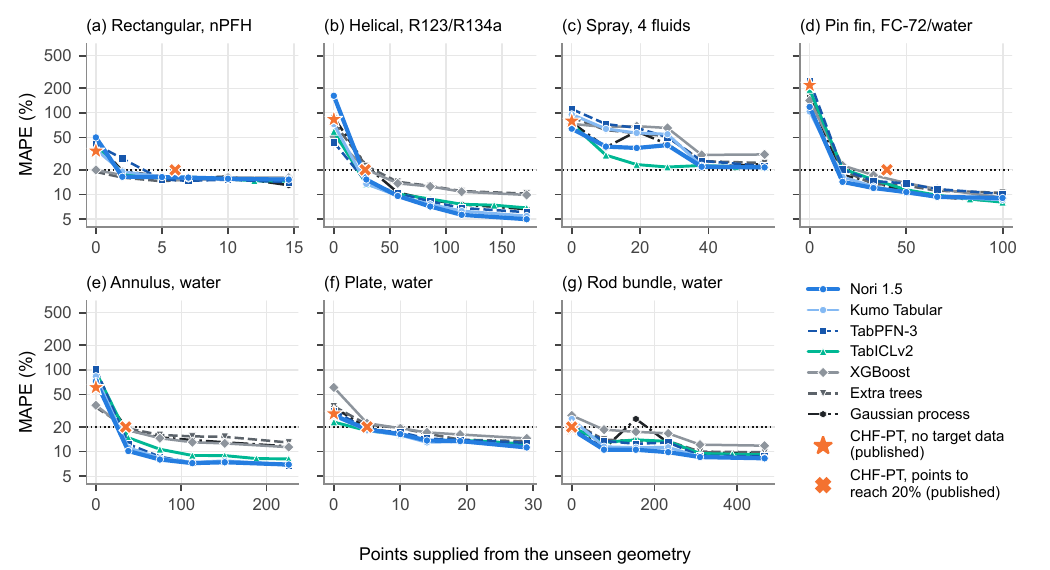}
\caption{Transfer to seven geometry families absent from the base data, averaged over five divisions. The dashed line marks 20\% error. CHF-PT: published values \cite{chfpt} on other test divisions.}\label{fig:trans}\end{figure}
Without data from the target geometry, no model was reliable, as shown in Fig.~\ref{fig:trans}. The error averaged over the seven families was 63--85\% for the four foundation models tested (73\% for Nori) and 59--69\% for the three tuned models, compared with a published 75\% for CHF-PT. In this case the prediction is determined by the Zuber correlation, which all of them use as the reference, and pre-training gave no advantage.

A few target points changed this result. To reach 20\% error in the average over five families, Nori and TabICLv2 needed 16 points, the Gaussian process 19, TabPFN-3 20, Kumo Tabular 22, extra trees 25 and XGBoost 33, compared with a published 22 for CHF-PT on other test divisions. With all available target points, the mean error was 11.0--11.6\% for the foundation models, 12.0\% for the Gaussian process, 13.7\% for extra trees and 14.8\% for XGBoost. This means that the foundation models were more accurate than the tree ensembles once target points were available, but the Gaussian process came close to them. However, the Gaussian process has to be refitted at each step and CHF-PT needs fine-tuning, whereas for a foundation model the new points are only added to the context.

\subsection{Published water-tube configurations}\label{sec:bench}
\begin{table}[t]\centering\footnotesize\setlength{\tabcolsep}{4pt}
\caption{Published results and own evaluations under six water-tube configurations reconstructed from five studies. Nori 1.5 (operating conditions only) and XGBoost (default settings): mean $\pm$ standard deviation over ten random splits. The evaluated points and the exclusion rules differ between the studies, so the columns are not a comparison on the same test points.}\label{tab:bench}
\begin{tabularx}{\textwidth}{@{}YrP{3.1cm}ccccc@{}}\toprule
 & & \multicolumn{3}{c}{Published} & \multicolumn{2}{c}{Nori 1.5, own splits} & XGBoost \\ \cmidrule(lr){3-5}\cmidrule(lr){6-7}\cmidrule(l){8-8}
Data set; inputs besides $D$, $P$, $G$ & $N$ & Best model & MAPE & rRMSE & MAPE & rRMSE & MAPE \\ \midrule
Dryout subset$^{a}$; inlet conditions & 9,265 & DNN ensemble, Biasi residual \cite{furlong25} & 1.85 & 2.79 & $1.09\pm0.03$ & $1.88\pm0.13$ & $2.65\pm0.14$ \\
Full set; inlet conditions & 24,579 & DNN, Bowring residual$^{b}$ \cite{furlong26a} & 2.90 & 4.28 & $1.33\pm0.03$ & $2.25\pm0.11$ & $3.15\pm0.14$ \\
Three sources and $\dhin\le0$ removed; $L$, $\xout$ & 22,872 & Residual network$^{c}$ \cite{cazzola} & 6.60 & 10.1 & $4.53\pm0.13$ & $8.5\pm0.4$ & $6.65\pm0.16$ \\
Full set; $L$, $\xout$ & 24,579 & Transformer$^{d}$ \cite{zhou24} & 7.22 & 12.3 & $4.83\pm0.14$ & $9.0\pm0.6$ & $7.31\pm0.15$ \\
$\dhin<0$ removed$^{e}$; $L$, $\xout$ & 24,321 & DNN, LUT residual \cite{furlong26c} & 8.29 & -- & $4.58\pm0.22$ & $8.7\pm0.7$ & $6.97\pm0.27$ \\
$\dhin<0$ removed$^{e}$; $\xout$ without $L$ & 24,321 & DNN, LUT residual \cite{furlong26c} & 12.68 & -- & $6.98\pm0.36$ & $14.0\pm1.9$ & $10.16\pm0.36$ \\
\bottomrule\end{tabularx}\\[3pt]\begin{minipage}{\textwidth}\footnotesize $N$: points in our reconstruction. Our splits: 80/10/10\% for the first four rows and 90/5/5\% for the last two. The exit quality was obtained from the measured CHF, so the last four rows are not predictions from inlet conditions alone. $^{a}$\,Criteria of Table 2 in Ref.~\cite{furlong25}, which used about 9,190 points. $^{b}$\,The published errors exclude cases not converged in the CTF code and the 12 largest errors. With the latter exclusion, Nori gave a MAPE of 1.25\%. $^{c}$\,Stratified by source, as in our splits. $^{d}$\,The published errors refer to all points, including the 64\% used for training. $^{e}$\,The study reports 24,320 points.\end{minipage}\end{table}
As presented in Table~\ref{tab:bench}, the mean MAPE of Nori was numerically lower than the published value in all six configurations, without a correlation or the LUT and without a change of its settings. With the inlet conditions as inputs, for example, its MAPE on the full set was 1.33\%, whereas the published value is 2.90\%. However, the evaluated points and the exclusion rules differ from those of the published studies, so these differences should not be regarded as improvements under the same conditions. In addition, XGBoost with default settings also had a lower error than the published value in the last two rows, so a part of the difference there comes from the published models. Near-duplicates explain little of the low error: without the test points that have a near-duplicate in the training set, the MAPE on the full set with inlet conditions increased only from 1.33\% to 1.38\%.

\begin{figure}[t]\centering\includegraphics[width=\textwidth]{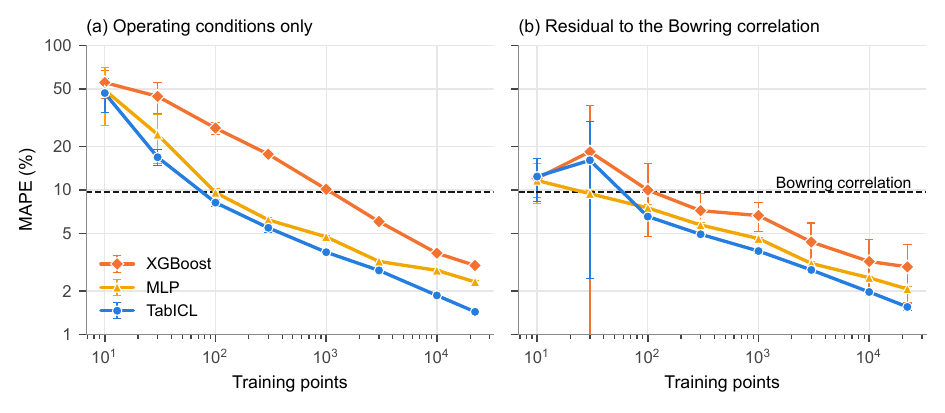}
\caption{MAPE against the number of training points on the full water-tube set with inlet conditions as inputs (random test part of 10\%, five splits). TabICL is TabICLv2; XGBoost and MLP used fixed settings.}\label{fig:curve}\end{figure}
The foundation model also needs less data, as shown in Fig.~\ref{fig:curve}. TabICLv2 reached a MAPE of 5.5\% with 300 points, whereas XGBoost needed between 3,000 and 10,000 points for the same error.

\subsection{New source with few points}
\begin{table}[t]\centering\small
\caption{rRMSE (\%) for 36 held-out sources against the number $k$ of points supplied from the new source. Mean $\pm$ standard deviation over five divisions. The lowest value in each column is bold.}\label{tab:few}
\begin{tabular}{@{}lcccc@{}}\toprule
Model & $k=0$ & 5 & 20 & 50 \\ \midrule
LUT & $6.31\pm0.04$ & $6.31\pm0.04$ & $6.31\pm0.04$ & $6.31\pm0.04$ \\ \midrule
XGBoost & $8.24\pm0.22$ & $7.07\pm0.25$ & $6.06\pm0.24$ & $5.49\pm0.19$ \\
MLP & $7.22\pm0.21$ & $6.35\pm0.35$ & $5.22\pm0.14$ & $4.63\pm0.15$ \\
TabICLv2 & $12.53\pm0.47$ & $6.24\pm0.51$ & $4.91\pm0.13$ & $4.41\pm0.14$ \\ \midrule
XGBoost+LUT & $\mathbf{5.79\pm0.09}$ & $\mathbf{5.16\pm0.12}$ & $\mathbf{4.35\pm0.07}$ & $3.90\pm0.06$ \\
MLP+LUT & $6.12\pm0.12$ & $5.51\pm0.21$ & $4.77\pm0.14$ & $4.28\pm0.07$ \\
TabICLv2+LUT & $6.17\pm0.08$ & $5.19\pm0.15$ & $4.37\pm0.08$ & $\mathbf{3.88\pm0.09}$ \\ \bottomrule
\end{tabular}\end{table}

\begin{figure}[t]\centering\includegraphics[width=\textwidth]{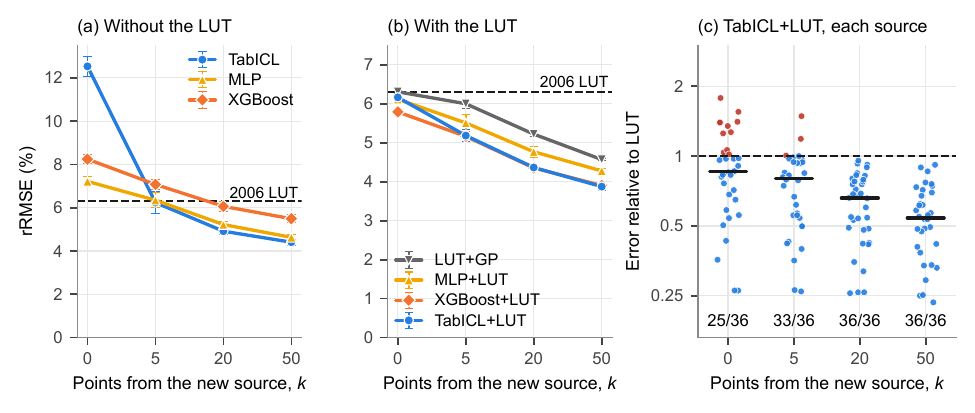}
\caption{Adaptation to a new source. (a,b) Pooled rRMSE without and with the LUT anchor; bars show the standard deviation over five divisions. (c) Error of TabICL+LUT (TabICLv2) relative to the LUT for each of the 36 sources; horizontal bars are medians and numbers count the sources where TabICL+LUT is better. LUT+GP: Gaussian process fitted to the LUT residuals of the $k$ points.}\label{fig:few}\end{figure}

Random splits do not represent data from a new test rig. In this benchmark, a few points from the new source had a large effect (Table~\ref{tab:few}, Fig.~\ref{fig:few}). TabICLv2+LUT had a lower error than the LUT in 25, 33, 36 and 36 of the 36 sources at $k=0$, 5, 20 and 50, respectively. At $k=50$ its pooled error was 39\% lower than that of the LUT. This is consistent with Yoladi \cite{yoladi}, where a calibration of the LUT with 20--30 points from the target source reduced the pooled error from 21.2\% to about 12\%.

Among the learned models, the result depends on the anchor. Without the LUT, the per-source error of TabICLv2 was 21--31\% lower than that of tuned XGBoost for $k\ge5$. With the LUT, it was 8\% lower than that of tuned XGBoost+LUT at $k=50$ (95\% interval 5--11\%) and not significantly different at $k\le5$, and the pooled errors were nearly equal. For the 1,328 independent tube points without calibration points, TabICLv2+LUT was 5\% worse per source than XGBoost+LUT (pooled 12.3\% against 11.7\%; LUT 12.7\%).

Changing the weights gave no improvement within the tested settings. Rank-8 LoRA \cite{lora} (learning rate $3\times10^{-4}$) and full fine-tuning (learning rate $10^{-5}$) were applied to TabICLv2+LUT for 600 steps in five source folds, with the best step chosen on validation sources. The per-source error ratios to the frozen model were 1.00--1.02.

\subsection{Two-phase inlet}\label{sec:hot}
\begin{figure}[t]\centering\includegraphics[width=.96\textwidth]{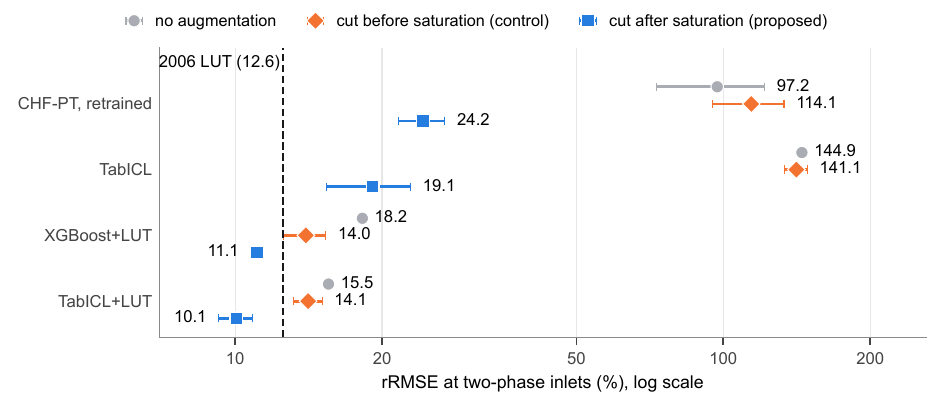}
\caption{rRMSE at the 258 measured points with $\xin>0$ when no measured two-phase inlet data were used in training. The proposed augmentation adds synthetic points made by cutting tubes. Bars show the standard deviation over ten draws of the augmentation (three seeds for CHF-PT). TabICL is TabICLv2.}\label{fig:hot}\end{figure}

When no two-phase inlet data are available, the models have to extrapolate to this region, as shown in Fig.~\ref{fig:hot}. Without the augmentation, no learned model reached the accuracy of the LUT (12.6\%). The rRMSE was 145\% for TabICLv2, 15.5\% with the LUT anchor, and 97\% for CHF-PT retrained on the same rows. By cutting tubes past saturation, these errors decreased to 19.1\%, 10.1\% and 24.2\%, respectively. On the other hand, the control, with cuts before saturation, did not help TabICLv2 or CHF-PT. This means that the improvement is mainly attributed to covering the missing region.

However, the augmentation has limits. Over all conditions, with no points from the new source, it increased the error of the tuned MLP+LUT from 6.1\% to 11.0\%, whereas it did not harm TabICLv2+LUT (6.2\% to 5.9\%). Therefore, it should be checked away from the target region before it is used with another model.

\section{Discussion}
\subsection{Why the general-purpose route works better}
The general-purpose models and CHF-PT differ in architecture, pre-training, training objective and inputs at the same time, so the results do not prove which of these factors is the cause. Nevertheless, three observations are helpful to understand the advantage.

First, the lower error was common to models with different architectures, sizes and developers, so it is not a feature of one network. The size alone does not explain it: EXAONE Tabular, with 21 million weights, is close in size to CHF-PT (17.8 million) and had half its error over all held-out points.

Second, the CHF database is small for training a Transformer from random weights. The results of CHF-PT varied strongly between seeds, and simpler tuned models were more accurate. We consider that pre-training on synthetic tables supplies general knowledge of how interacting functions of several variables behave, so that the CHF data are needed only to identify which function applies. The unseen data sets support this view. The tuned models came close to the foundation models on the random partitions, where neighboring points from the same experiment are available, but not when the experiment was new (Table~\ref{tab:lodo}).

Third, physical anchors were not needed inside the data range. Seven of the nine models performed better without the correlation columns. The anchors became useful outside the range: the LUT reduced the error of TabICLv2 for unseen sources without calibration points by half (12.5\% to 6.2\%).

\subsection{Where the advantage ends}
\begin{table}[t]\centering\small
\caption{Summary of the benchmarks. A negative change means a lower error for the foundation model.}\label{tab:sum}
\begin{tabularx}{\textwidth}{@{}P{3.8cm}P{3.6cm}YP{3.6cm}@{}}\toprule
Benchmark & Compared with & Metric & Change in error \\ \midrule
All data, test points & CHF-PT & micro / macro MAPE & $-47$\% / $-54$\% \\
All data, held-out points & CHF-PT & micro / macro MAPE & $-56$\% / $-55$\% \\
All data, held-out points & tuned RealMLP & micro / macro MAPE & $-30$\% / $-19$\% \\
All data, held-out points & tuned Gaussian process & micro / macro MAPE & $-31$\% / $-19$\% \\
Unseen water-tube data set & CHF-PT (published) & MAPE / median error & $-17$\% / $-35$\% \\
Unseen water-tube data set & tuned models (six) & MAPE & $-43$ to $-60$\% \\
Unseen geometry, no data & CHF-PT (published) & MAPE & similar (73\% and 75\%) \\
Unseen geometry & CHF-PT (published) & points to reach 20\% & 16 against 22 \\
Unseen geometry & tuned Gaussian process & points to reach 20\% & 16 against 19 \\
Published configurations & best published model & MAPE & lower in all six (not the same test points) \\
New source, $k\ge5$ & tuned XGBoost, no LUT & per-source rRMSE & $-21$ to $-31$\% \\
New source, $k=5$ and 50 & LUT & pooled rRMSE & $-18$\% and $-39$\% \\
New source, $k\le5$ & tuned XGBoost+LUT & per-source rRMSE & not significant \\
Two-phase inlet withheld & LUT & rRMSE & $-20$\% with truncation \\
Independent tubes, $k=0$ & tuned XGBoost+LUT & per-source rRMSE & $+5$\% \\ \bottomrule
\end{tabularx}\end{table}

Table~\ref{tab:sum} summarizes the comparisons. The advantage was large when the context contained relevant data. It decreased when a good physical anchor carried most of the information, as for the new sources with the LUT, and it disappeared when the context contained nothing relevant, as for an unseen geometry. This means that in-context learning interpolates between measured experiments and does not supply missing physics. Therefore, a curated database such as that of Ref.~\cite{chfpt} remains essential, because it is what the general-purpose model reads.

\subsection{Data quality}
The benchmark is limited by its data as well as by the models. Of the 9,671 held-out rows, 96 are displaced or doubtful, and they caused 37\% of the mean error of Nori. The agreement of independent models on a large error is a useful test of a database, and the 282 displaced rows were found in this way.

A part of the remaining error is experimental. At nearly identical conditions, the measurements in Fig.~\ref{fig:trends}(c) differ by more than 10\%. Hence, a MAPE of about 1--2\% for water tubes on a random split should be read as interpolation within the same experiments, not as the accuracy of CHF prediction in general. The benchmark with unseen data sets gives a more realistic value of about 11--13\%.

\subsection{Practical use}
There is no training step, and data from a new experiment are used by adding their rows to the table. The predicted distribution directly gives a lower limit: on the test points, 5.1\% of the measurements were below the 5\% quantile. The calibration should be repeated with data from the intended application. On the other hand, the time saved in training is needed at inference. The prediction of 9,671 points took 25\,s with TabICLv2 and up to 11\,min with Nori on a shared RTX 3090, whereas CHF-PT processes 2,875 points per second on a GPU \cite{chfpt}. For repeated use inside a subchannel code, a fast surrogate fitted to the foundation model may be preferable. For a new test rig with water tubes, the LUT remains a competitive baseline until a few calibration points are available. This study compared prediction errors only, and a safety evaluation needs further steps.

\section{Conclusions}
In this study, two routes to a CHF foundation model were compared: pre-training on CHF data, and supplying the CHF data as context to a general-purpose tabular foundation model with frozen weights. The findings of this study are as follows:

\begin{enumerate}\renewcommand{\labelenumi}{\roman{enumi})}
\item All nine general-purpose models had a lower MAPE over all test points than CHF-PT. The model selected on the validation data, Nori 1.5, reduced it from 7.5\% to 4.0\%, and from 19.6\% to 9.0\% in the average over 19 fluid--geometry domains.
\item Eight of the nine models also had a lower MAPE over all points than each of the 14 tuned conventional and deep-learning models. In the average over the domains, only Nori was better than the best of them, a Gaussian process, and this difference was not significant on the test points alone.
\item The prediction intervals of Nori were calibrated as released, and their median width was about one third of that of CHF-PT. The parametric trends agreed well with the measurements and with the LUT, except that the local effect of the heated length was underestimated.
\item The public database contains 282 rows with displaced columns. When these and other doubtful rows were excluded, the advantage over CHF-PT remained, with held-out errors of 2.3\% and 5.0\%.
\item When complete water-tube data sets were withheld, the MAPE of Nori was 12.9\%, compared with a published 15.4\% for CHF-PT and 23--32\% for six tuned models.
\item With 5 and 20 points from a new source and the LUT as an anchor, a frozen foundation model was better than the LUT in 33 and 36 of 36 sources, respectively. Fine-tuning gave no further improvement.
\item The advantage disappeared when the context had no relevant data. For two-phase inlets, synthetic training points derived from the heat balance reduced the error below that of the LUT when the LUT was used as an anchor. For a new geometry, measured points are needed.
\end{enumerate}
These results indicate that, for CHF, supplying the data as context to a general-purpose foundation model is more effective than training a specific one. In a future study, the approach will be verified with new measurements for geometries and fluids that are not included in the present database, and the heated side, the axial power profile and the surface condition will be added to the table.

\section*{CRediT authorship contribution statement}
\textbf{Doyeong Lim:} Conceptualization, Methodology, Software, Validation, Formal analysis, Investigation, Data curation, Visualization, Writing -- original draft, Writing -- review \& editing, Funding acquisition, Project administration.

\section*{Declaration of competing interest}
The author declares no conflicts of interest.

\section*{Declaration of generative AI and AI-assisted technologies in the manuscript preparation process}
During the preparation of this work, the author used Claude to improve the language and clarity of the manuscript. After using this tool, the author reviewed and edited the content as needed and takes full responsibility for the content of the published article.

\section*{Acknowledgements}
This work was supported by the National Research Foundation of Korea(NRF) grant funded by the Korea government(MSIT) (No. RS-2026-25470750).

\section*{Data availability}
The water-tube database \cite{nrc} and the multi-fluid database \cite{chfpt} are public. The foundation-model weights are available from their developers under the licenses in Table~\ref{tab:fms}.

\section*{Code availability}
The code for the benchmarks, the analysis and the result figures, together with the predictions of all models and the list of the corrected database rows, is available at \url{https://github.com/TH-dyLIM/CHF-Tabular-Foundation-Models}.

\appendix
\section{Sources of the water-tube database}
{\footnotesize\setlength{\tabcolsep}{4pt}
\begin{table}[h!]\centering
\caption{The 36 sources with at least 100 points, with the rRMSE (\%) of the LUT and of TabICLv2+LUT when the source is held out. The numbers of sources in the text were counted before rounding. $N_{+}$: points with $\xin>0$. K: taken from the Kirillov database; T: table number in the report. Very low errors at $k=0$ (for example Groeneveld 1985 and Griffel 1965) indicate that similar or duplicated data exist in other sources.}\label{tab:src}
\resizebox{\textwidth}{!}{\begin{tabular}{@{}lrrccccrrrr@{}}\toprule
 & & & $D$ & $L$ & $P$ & $G$ & & \multicolumn{3}{c}{TabICL+LUT} \\ \cmidrule(l){9-11}
Source & $N$ & $N_{+}$ & mm & m & MPa & Mg\,m$^{-2}$\,s$^{-1}$ & LUT & $k=0$ & 5 & 50 \\ \midrule
Zenkevich$^{\mathrm K}$ & 5,252 & -- & 4--15 & 0.25--6 & 5.9--20 & 0.5--8 & 4.6 & 4.5 & 4.5 & 4.1 \\
Smolin 1979$^{\mathrm K}$ & 2,928 & -- & 3.8--16 & 0.69--6 & 2.9--18 & 0.49--7.7 & 4.6 & 3.9 & 3.7 & 3.2 \\
Kirillov 1984 & 2,401 & -- & 7.7--8.1 & 0.99--6 & 6.4--18 & 0.49--4.2 & 4.9 & 4.8 & 4.8 & 4.5 \\
Becker et al.\ 1971 & 1,435 & -- & 10 & 1--5 & 3--20 & 0.16--7.6 & 4.9 & 2.5 & 2.4 & 2.3 \\
Soderquist 1994 & 1,250 & -- & 8--8.1 & 1--6 & 0.97--20 & 0.25--6.1 & 6.4 & 5.5 & 5.4 & 4.9 \\
Alekseev 1964$^{\mathrm K}$ & 1,057 & -- & 10 & 1--5 & 9.8--20 & 0.22--7.6 & 5.2 & 2.2 & 2.2 & 2.1 \\
Zenkevich 1974 & 835 & -- & 4.8--13 & 1--6 & 5.9--20 & 0.5--6.7 & 4.8 & 2.7 & 2.7 & 2.6 \\
Becker 1963, AE-114 & 809 & -- & 10 & 0.6--2.5 & 0.52--4.9 & 0.1--2.5 & 6.8 & 5.2 & 3.8 & 2.6 \\
Becker 1965, AE-177 T1.2 & 752 & -- & 10--13 & 0.4--3 & 0.22--3.8 & 0.11--1.6 & 7.0 & 4.1 & 3.5 & 2.4 \\
Becker 1965, AE-177 T1.1 & 749 & 1 & 3.9--10 & 0.96--3.1 & 0.24--5.8 & 0.15--2.4 & 6.7 & 6.0 & 5.4 & 3.9 \\
Becker et al.\ 1965, AE-178 & 661 & -- & 3.9--10 & 1--3.5 & 1.1--9.9 & 0.22--5.5 & 4.7 & 3.4 & 3.2 & 2.6 \\
Smolin 1962$^{\mathrm K}$ & 616 & -- & 3.8--11 & 0.78--4 & 7.8--20 & 0.5--7.6 & 5.3 & 1.4 & 1.4 & 1.3 \\
Kim et al.\ 2000 & 482 & -- & 6--12 & 0.3--1.8 & 0.1--0.95 & 0.04--0.28 & 11.9 & 16.7 & 11.2 & 5.8 \\
Not identified & 384 & 2 & 5.6--13 & 0.43--2 & 5.3--7.5 & 0.41--5.6 & 8.8 & 7.5 & 6.5 & 2.9 \\
Zenkevich 1971$^{\mathrm K}$ & 361 & -- & 7.8--8.1 & 7--20 & 6.9--18 & 1--2.8 & 5.8 & 7.8 & 5.4 & 3.9 \\
Peterlongo et al.\ 1966 & 342 & 35 & 15 & 2.2--4 & 4.9--6.6 & 1--4 & 11.5 & 7.9 & 4.6 & 2.9 \\
Hewitt 1965 & 289 & 11 & 9.3 & 0.61--3 & 0.11--0.21 & 0.091--0.3 & 8.6 & 9.0 & 6.8 & 4.9 \\
Unnamed$^{\mathrm K}$ & 271 & -- & 8 & 0.24--0.4 & 0.17--3.1 & 2--7.1 & 7.4 & 7.6 & 6.9 & 5.5 \\
Lee 1966 & 257 & -- & 14 & 0.64--1.5 & 8.6--12 & 0.53--3.4 & 4.0 & 4.2 & 3.7 & 2.4 \\
Yin et al.\ 1988 & 250 & -- & 13 & 3.7 & 1--20 & 1.9--2.1 & 7.2 & 6.9 & 4.0 & 2.1 \\
Tong 1994 & 218 & -- & 6.2--13 & 0.76--3.7 & 5.2--14 & 0.68--8 & 7.1 & 2.5 & 2.5 & 2.4 \\
Griffel 1965 & 218 & -- & 6.2--13 & 0.91--1.9 & 5.2--10 & 0.94--7.8 & 4.7 & 1.2 & 1.2 & 1.1 \\
Bennett et al.\ 1965 & 198 & -- & 9.2--13 & 1.7--5.6 & 6.6--7.5 & 0.62--5.8 & 4.0 & 2.2 & 2.2 & 1.9 \\
Olekhnovitch 1991--1999 & 194 & -- & 8 & 0.75--3.5 & 0.53--4 & 0.99--6.1 & 5.7 & 7.2 & 6.8 & 4.2 \\
Becker 1965, AE-177 T1.3 & 169 & -- & 6.1--10 & 1--2 & 0.98--4 & 0.17--3.2 & 5.3 & 3.4 & 3.2 & 2.6 \\
Alessandrini et al.\ 1963 & 161 & 111 & 15 & 0.8--2.5 & 4.8--5.1 & 1.1--4.1 & 10.1 & 14.1 & 10.0 & 6.3 \\
Bailey \& Lee 1969 & 157 & -- & 9.3 & 3 & 6.9--18 & 0.96--4.2 & 3.5 & 2.9 & 3.0 & 1.9 \\
Era et al.\ 1966 & 151 & 89 & 6 & 1.6--4.8 & 6.8--7 & 1.1--3 & 11.7 & 16.3 & 9.7 & 6.2 \\
Kureta 1997 & 140 & -- & 2--6 & 0.05--0.68 & 0.1 & 0.0082--7.2 & 18.8 & 15.6 & 14.9 & 11.5 \\
Burch \& Hufschmidt 1965 & 134 & -- & 10 & 0.35 & 1.1--3.1 & 0.93--3.8 & 6.1 & 6.1 & 6.1 & 5.2 \\
Williams \& Beus 1980 & 128 & -- & 9.5 & 1.8 & 2.8--15 & 0.32--4.7 & 3.6 & 4.5 & 3.6 & 2.8 \\
Groeneveld 1985 & 117 & -- & 10 & 1--2 & 7.9--20 & 0.28--2.8 & 5.2 & 0.8 & 0.8 & 0.8 \\
Cheng et al.\ 1983 & 116 & -- & 4.8--12 & 0.39--0.74 & 0.1--0.7 & 0.05--0.75 & 19.1 & 34.0 & 28.4 & 10.7 \\
Bailey 1977 & 113 & 5 & 15 & 3.8--5.4 & 1.4--7.1 & 0.049--1.4 & 4.6 & 7.1 & 3.8 & 1.9 \\
Babarin et al.\ 1969 & 103 & -- & 12 & 0.96--1.8 & 0.29--0.31 & 0.1--0.5 & 20.4 & 16.6 & 8.6 & 3.2 \\
Mayinger et al.\ 1966 & 102 & 2 & 7 & 0.56--0.98 & 1.9--10 & 2.3--3.6 & 12.3 & 11.9 & 11.4 & 8.8 \\
\bottomrule\end{tabular}}\end{table}}

\section{Settings of the comparison models}
Table~\ref{tab:space} lists the ranges searched for the comparison models on the multi-fluid database. Each model had 30 trials, with three exceptions. For ridge regression, only the target form was selected. In the case of $k$-nearest neighbors, the 30 trials contained 24 different settings because the search space is small. Two of the 30 trials for support vector regression had not converged after more than eight hours and were left out.
\begin{table}[h!]\centering\footnotesize
\caption{Search ranges of the comparison models. The target form ($\ln q$ or the residual to the Zuber correlation) was searched for every model. Settings: number of different settings evaluated. $^{l}$ sampled on a logarithmic scale.}\label{tab:space}
\begin{tabularx}{\textwidth}{@{}P{2.9cm}Yr@{}}\toprule
Model & Ranges & Settings \\ \midrule
Ridge regression & penalty $10^{-4}$--$10^{4}$, by internal cross-validation & 2 \\
$k$-nearest neighbors & 1--20 neighbors; uniform or distance weights; Manhattan or Euclidean distance & 24 \\
Gaussian process & Mat\'ern-5/2 kernel with one length scale per input, optimized by marginal likelihood; initial length scale 1--10$^{l}$, noise 0.01--0.2$^{l}$ & 30 \\
Support vector regression & radial kernel; $C$ 0.3--300$^{l}$; $\gamma$ 0.001--0.3$^{l}$; $\varepsilon$ 0.001--0.1$^{l}$ & 28 \\
Random forest, extra trees & 300 trees; share of features per split 0.15--1; 1--5 points per leaf & 30 each \\
XGBoost & depth 4--10; learning rate 0.01--0.2$^{l}$; 300--3,000 trees$^{l}$; row share 0.6--1; column share 0.5--1; L2 penalty 0.01--20$^{l}$ & 30 \\
LightGBM & as XGBoost; 15--255 leaves$^{l}$ & 30 \\
CatBoost & depth 4--9; learning rate 0.02--0.3$^{l}$; 500--3,000 trees$^{l}$; L2 penalty 0.5--20$^{l}$ & 30 \\
MLP & 2--8 layers; width 64--768$^{l}$; dropout 0--0.4; learning rate $10^{-4}$--$5\times10^{-3}$$^{l}$; weight decay $10^{-6}$--$10^{-3}$$^{l}$; label embedding 4--64 & 30 \\
ResNet & 1--8 blocks; width 64--512$^{l}$; hidden factor 1--4; hidden dropout 0--0.5; residual dropout 0--0.3; learning rate, weight decay and label embedding as MLP & 30 \\
TabM & 1--5 blocks; width 128--1,024$^{l}$; dropout 0--0.5; learning rate $3\times10^{-4}$--$5\times10^{-3}$$^{l}$; weight decay $10^{-5}$--$10^{-1}$$^{l}$; with or without piecewise-linear embeddings & 30 \\
RealMLP & 2--6 layers; width 128--768$^{l}$; dropout 0--0.4; learning rate 0.01--0.2$^{l}$; weight decay $10^{-4}$--$10^{-1}$$^{l}$; scale of the numerical embedding 0.02--1$^{l}$ & 30 \\
FT-Transformer & 1--6 layers; token size 64, 128, 192 or 256; attention and feed-forward dropout 0--0.4; residual dropout 0--0.2; learning rate $3\times10^{-5}$--$10^{-3}$$^{l}$; weight decay $10^{-6}$--$10^{-3}$$^{l}$ & 30 \\ \bottomrule
\end{tabularx}\end{table}

\section{Versions of the foundation models}
Table~\ref{tab:soft} gives the package and the weight file used for each foundation model. The revision is the first part of the commit identifier of the weight repository on Hugging Face. The conventional models used scikit-learn 1.9.1, XGBoost 3.5.0, LightGBM 4.7.0 and CatBoost 1.2.10, the networks pytabkit 1.8.0, and the search Optuna 5.1.0.
\begin{table}[h!]\centering\footnotesize
\caption{Packages, weight revisions and rows read as context. Copies: transformed copies of the table over which the prediction is averaged.}\label{tab:soft}
\begin{tabular}{@{}llllr@{}}\toprule
Model & Package & Revision & Copies & Context rows \\ \midrule
Nori 1.5 & synthefy-nori 0.27.0 & 91af734 & 4 & 22,600 \\
Kumo Tabular, large & structured-data-models 0.4.0 & 42d43f7 & 8 & 22,600 \\
EXAONE Tabular 1.0 & exaonetabular 1.0.0 & cc9242c & 8 & 22,600 \\
TabPFN-3 & tabpfn 10.5.0 & 24a16a8 & 8 & 22,600 \\
TabFM 1.1 & tabfm 1.0.1 & d7cfd3b & 8 & 22,600 \\
TabICLv2 & tabicl 2.2.1 & 4dcd344 & 8 & 22,600 \\
Mitra-2 & autogluon.tabular 1.6.4 & 246c7d3 & 1 & 8,192 \\
TabDPT 1.3 & tabdpt 1.3.2 & a5ca6e0 & 8 & 22,600 \\
TabPFN v2 & tabpfn 10.5.0 & 02a4470 & 8 & 10,000 \\ \bottomrule
\end{tabular}\end{table}
\FloatBarrier

\end{document}